\pdfoutput=1
\documentclass{article}

\PassOptionsToPackage{numbers, sort&compress}{natbib}

\usepackage[dblblindworkshop, final]{neurips_2026}
\workshoptitle{Sim2Science: ML with Imperfect Scientific Models}
\makeatletter
\renewcommand{\@noticestring}{\@trackname\ Extended version.}
\makeatother

\usepackage[utf8]{inputenc}
\usepackage[T1]{fontenc}
\usepackage[hidelinks]{hyperref}
\usepackage{url}
\usepackage{booktabs}
\usepackage{multirow}
\usepackage{amsfonts}
\usepackage{amsmath}
\usepackage{nicefrac}
\usepackage{microtype}
\usepackage[table]{xcolor}
\usepackage{graphicx}
\usepackage{subcaption}
\usepackage{enumitem}
\usepackage{placeins}
\setlist[itemize]{leftmargin=*,itemsep=1pt,topsep=2pt,parsep=0pt}

\hypersetup{
  pdftitle={A Foundation Model for Time-Harmonic Electromagnetic Behavior},
  pdfauthor={Christopher M. Bryant, Hao Liu, Nathan Mirman, Tommaso Dreossi, Roberto Riganti, Noah Kessler, Ruichen Zhao, Michael Frei},
}

\newcommand{\relL}{\ensuremath{\mathrm{rel}\text{-}L_2}}
\newcommand{\pmv}[2]{#1\,{\ensuremath{\scriptstyle\pm\,#2}}}
\newcommand{\msci}[3]{\ensuremath{\vcenter{\hbox{\shortstack{#1\\[-1pt]{\scalebox{0.62}{\scriptsize(#2,\,#3)}}}}}}}
\newcommand{\metricrowstrut}{\rule[-1.5ex]{0pt}{4.4ex}}

\title{A Foundation Model for Time-Harmonic Electromagnetic Behavior}

\author{%
  Christopher M.~Bryant\thanks{Corresponding author: \texttt{chris@arenaphysica.com}}\quad
  Hao Liu\quad
  Nathan Mirman\quad
  Tommaso Dreossi\\
  \textbf{Roberto Riganti}\quad
  \textbf{Noah Kessler}\quad
  \textbf{Ruichen Zhao}\quad
  \textbf{Michael Frei}\\
  Arena Physica\\
}

\begin{document}

\maketitle
\setcounter{footnote}{0}

\begin{abstract}
\hyphenpenalty=10000
\exhyphenpenalty=10000
3D electromagnetic (EM) systems underpin semiconductor packaging, conformal antennas, and consumer devices such as phones and wearables. Full-wave simulations are necessary to model these systems but remain costly across large design and frequency spaces, while existing surrogates typically specialize in a narrow design family and predict either fields or aggregate responses. We introduce the first EM foundation model for complex 3D systems, predicting both electromagnetic fields and scattering parameters for unseen devices. Our contribution is threefold. First, we generate a corpus of approximately 250k simulations spanning 25 template families of 3D printed-circuit-board and package structures. Second, we train a 340M-parameter model that predicts complex-valued electric and magnetic fields at arbitrary locations and S-parameters across frequencies and port pairs. Finally, we introduce \texttt{EMVal}, the first public evaluation suite for EM foundation models covering both data modalities. We find that joint field and S-parameter supervision largely preserves in-distribution S-parameter accuracy while reducing out-of-distribution error relative to S-parameter-only training, suggesting that field supervision encourages representations that generalize more effectively across geometry families. Also, ablations identify impedance-aware target scaling, a heteroscedastic field objective, and relative spatial encoding as critical to accurate complex-field prediction. Ultimately, our model's full EM vector-field predictions provide a rich physical description of unseen devices that enables design-critical downstream calculations and visual debugging, opening a path toward general-purpose learned models of EM systems.
\end{abstract}

\section{Introduction}
\label{sec:intro}

Modern electronic systems often rely on structures such as interconnects, filters, and antennas to control how electromagnetic (EM) energy propagates, couples, and radiates. Designing these structures typically requires repeated full-wave simulations using numerical techniques such as the finite-element method (FEM). Given a three-dimensional geometry, material distribution, port configuration, and excitation frequency, a commercial FEM solver computes the complex-valued fields $\mathbf{E}$ and $\mathbf{H}$ and the matrix of complex-valued scattering parameters (S-parameters, which describe how energy is transmitted and reflected between ports). These solvers are accurate, but costly across design iterations and frequency sweeps. Learned surrogates amortize this cost, but existing models generally specialize to a narrow design family or output modality.

Progress is limited by the absence of a large, geometrically diverse corpus of field and S-parameter data, a model that predicts both outputs across three-dimensional structures, and a common evaluation protocol.

In this paper, we make the following contributions:
\begin{itemize}
\item \textbf{A procedural dataset-generation pipeline.} We describe a flexible pipeline that creates geometrically diverse 3D design and simulation data, including both traditional and unconventional design families, along with their simulated near-field and S-parameter values.
\item \textbf{A foundation model for time-harmonic electromagnetic behavior.} For an input with arbitrary 3D geometric structure, dielectric and metallic material properties, and a collection of ports, our model predicts (1) the complex 3D electric and magnetic field values at an arbitrary query location and excitation frequency, and (2) the complex S-parameter values given an excited port, receiving port, and excitation frequency.
\item \textbf{An evaluation suite, \texttt{EMVal}.} We introduce a collection of metrics and datasets for standardized evaluation of time-harmonic EM foundation models.\footnote{\texttt{EMVal} is available at \url{https://huggingface.co/datasets/ArenaPhysica/EMVal}.}
\end{itemize}

\section{Related work}
\label{sec:related}

Learned EM models divide broadly into response surrogates and field solvers. RF and microwave response surrogates range from component-specific low-dimensional parameterizations~\citep{feng2017neurotf,torun2020causal} to image- and frequency-conditioned emulators developed for inverse design over broader but still two-dimensional, fabrication-constrained design spaces~\citep{karahan2024inverse,bi2025frequencyquery}. Full-field prediction includes frequency-domain Maxwell solvers for planar photonic devices~\citep{gu2022neurolight,chen2022waveynet} and, more recently, 3D scattering models for canonical metallic targets, periodic metasurfaces, and surface meshes~\citep{jiang2024complexdeeponet,furat2025metasurface,jiang2026gtc3dem}. Learned subdomain operators have also been used as preconditioners for conventional two-dimensional transverse-electric solvers~\citep{mao2026maxwell}. We are not aware of prior work that predicts both complex vector $\mathbf{E}$ and $\mathbf{H}$ over diverse multilayer PCB and package geometries, conditioned jointly on arbitrary position, frequency, and excited port.

In fluid dynamics, UPT provides a common query interface for meshes, grids, and particles, while AB-UPT scales it to automotive CFD meshes with up to 150 million cells~\citep{alkin2024upt,alkin2025abupt}. Poseidon instead pretrains across diverse operators and adapts to 15 downstream PDE tasks, including physics absent from pretraining~\citep{herde2024poseidon}. Collectively, these works move beyond surrogates fitted to a single parameterized design family through broad pretraining, adaptation across tasks, or discretization-independent interfaces. We find no analogous pretrained model for time-harmonic electromagnetics.

Architecturally, our system combines the occupied-volume patch encoder of Volt~\citep{yilmaz2026volt} with the encode--compress--query interface of UPT~\citep{alkin2024upt}. Unlike Volt, which applies 3D rotary position embeddings to discrete patch indices, we compute rotations from continuous physical coordinates, making attention depend on metric displacement. Unlike UPT, we do not evolve a latent state: time-harmonic response is stationary at a specified frequency, so frequency and port excitation enter as query conditions and the encoded geometry is reused directly across queries.

\section{Methods}
\label{sec:methods}

\subsection{Dataset construction}
\label{sec:dataset}

We construct a training dataset of $\sim$250k time-harmonic EM simulations of excited three-dimensional printed circuit board (PCB) structures. Each design in the corpus is generated by first selecting one of 25 design families and then sampling values for the parameters of that family's template. For in-distribution validation, we randomly hold out $\sim$6k designs from the training set. For out-of-distribution evaluation, we generate a dataset of $\sim$2k designs from two additional design families that are fully excluded from the training set. Appendix~\ref{app:families} details the design families and their board counts.

\begin{figure}[t]
\centering
\begin{subfigure}[b]{0.235\linewidth}
\includegraphics[width=\linewidth]{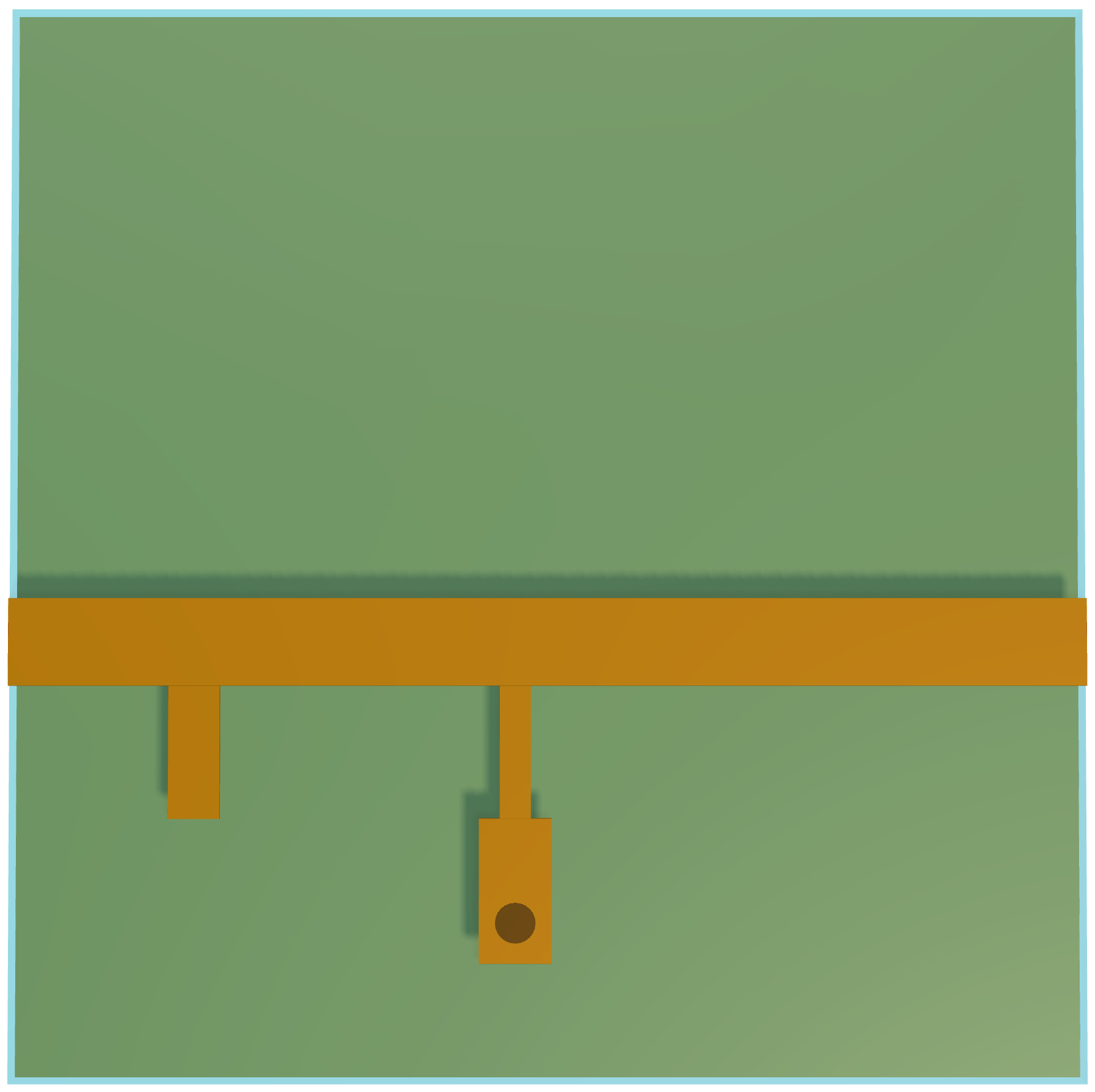}
\caption{}
\end{subfigure}\hfill
\begin{subfigure}[b]{0.235\linewidth}
\includegraphics[width=\linewidth]{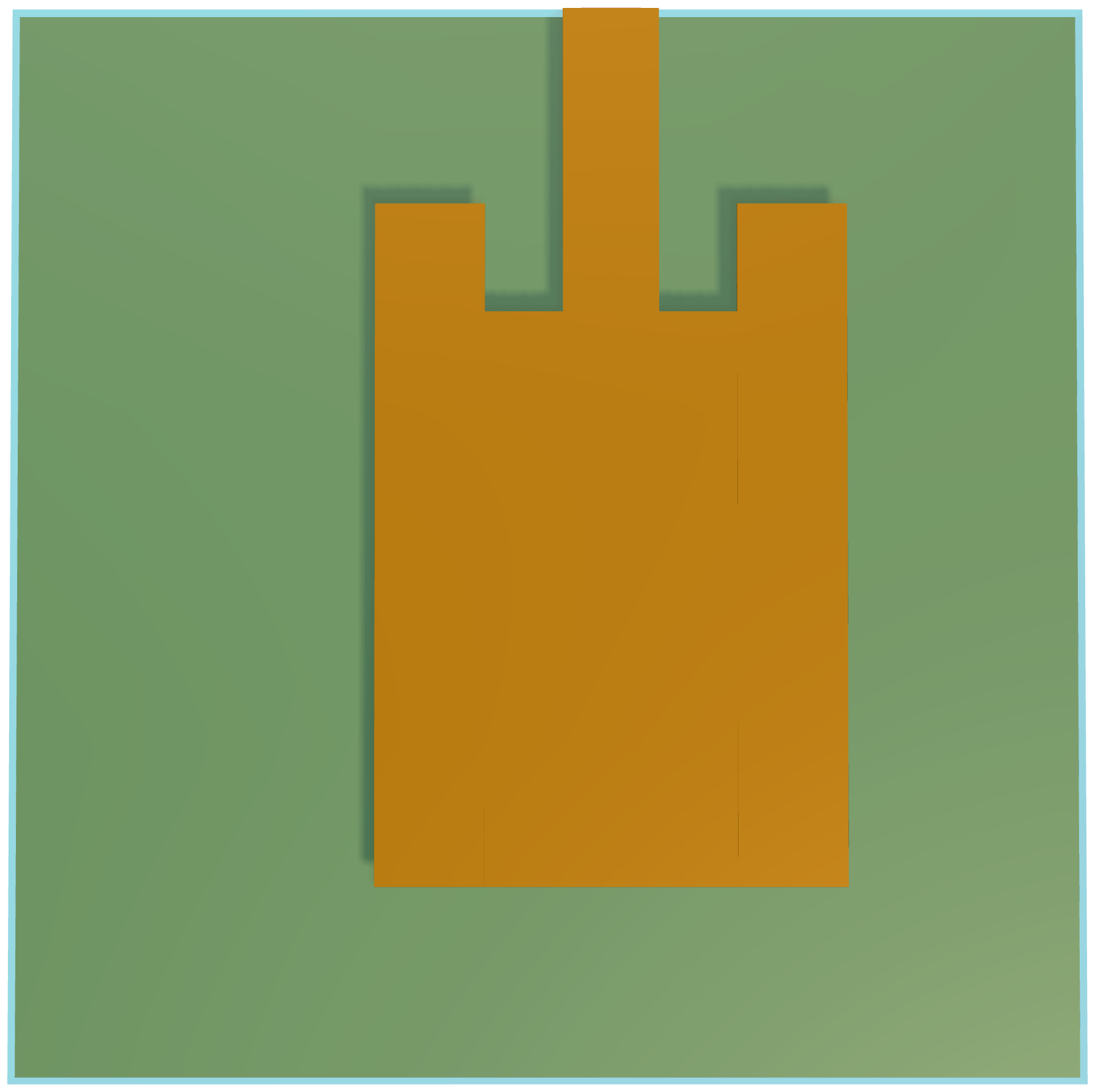}
\caption{}
\end{subfigure}\hfill
\begin{subfigure}[b]{0.235\linewidth}
\includegraphics[width=\linewidth]{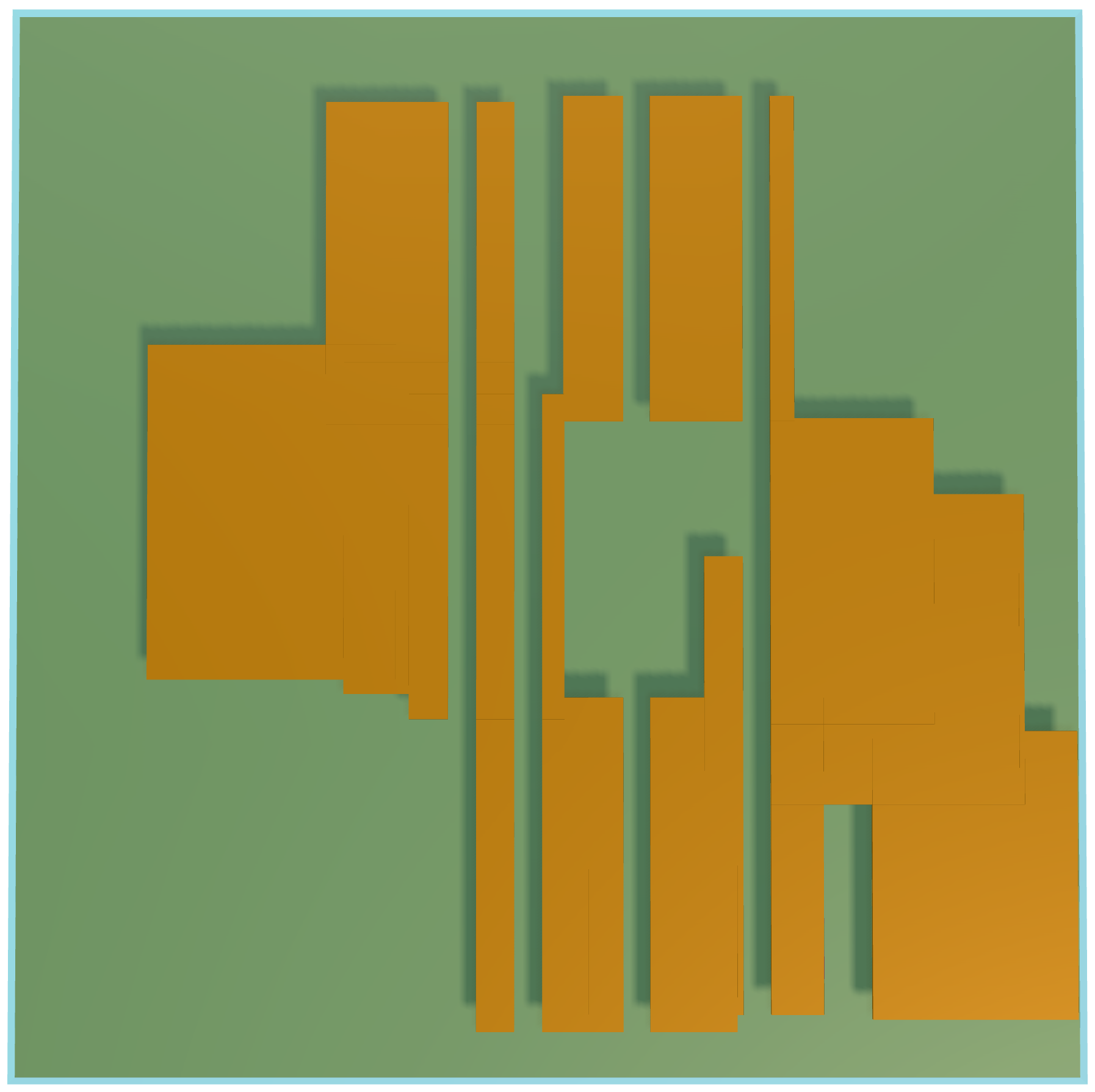}
\caption{}
\end{subfigure}\hfill
\begin{subfigure}[b]{0.235\linewidth}
\includegraphics[width=\linewidth]{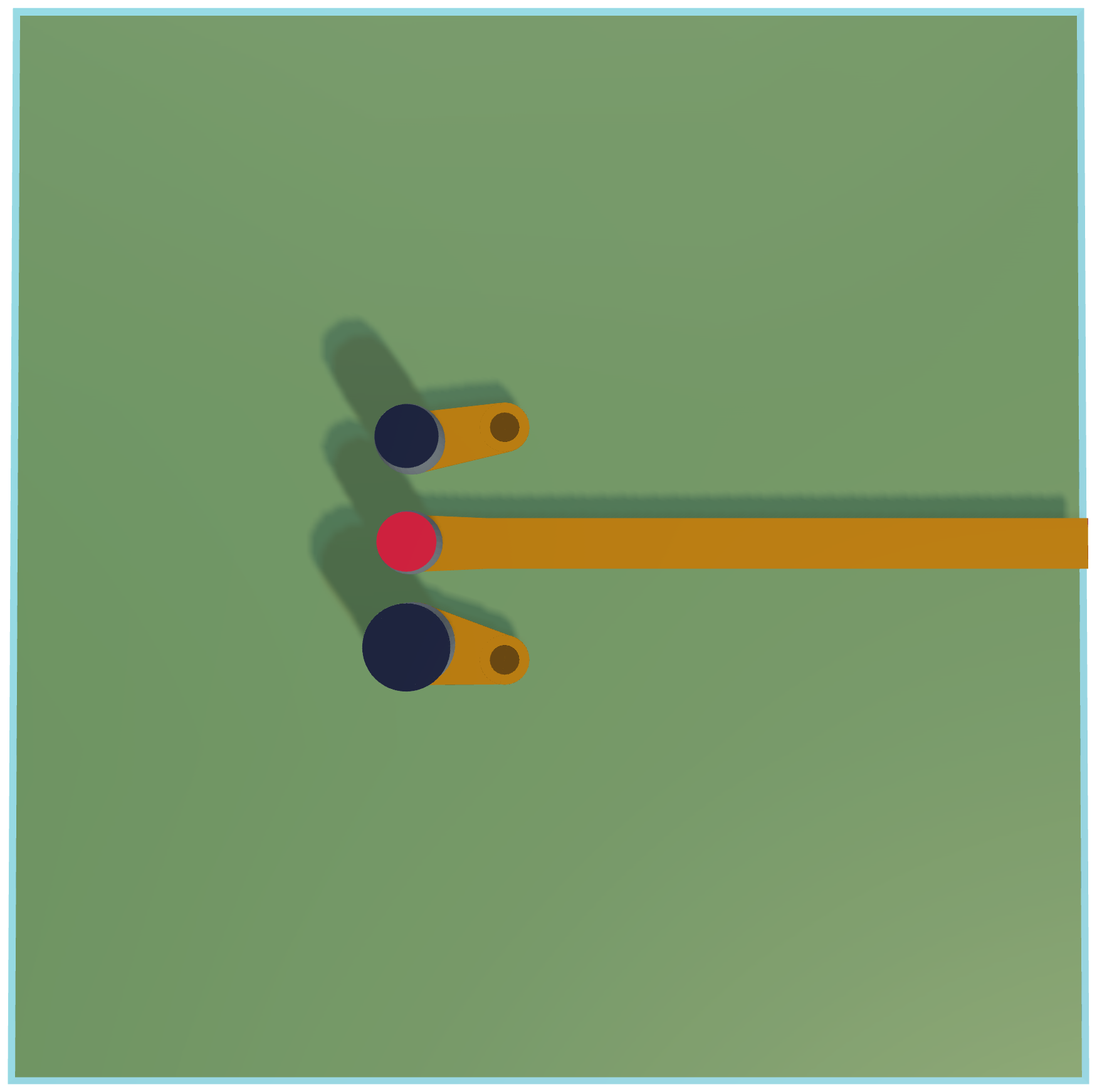}
\caption{}
\end{subfigure}
\caption{\textbf{Example designs.} Four boards drawn from distinct design families: (a) a $\pi$ matching network, (b) a patch antenna, (c) a free-form rectilinear layout, and (d) a BGA package with solder balls and an escape trace. Copper is shown in gold, ground plane in green, dielectric is transparent, vias are brown, port signal pins are red, and port ground pins are black.}
\label{fig:designs}
\end{figure}

The PCB design families include a mix of common devices in RF and microwave engineering that exhibit useful electromagnetic behavior (e.g. transmission-line structures, filters, resonators, matching networks, antennas, and ball grid array (BGA) packages), as well as unconventional randomly-generated designs intended to increase the geometric diversity of the dataset. Each design family includes configurable properties like trace widths and lengths, gap and coupling distances, resonator counts, stub positions, turn counts and pitches, feed placements, via positions, etc. Figure~\ref{fig:designs} shows a collection of representative designs.

All boards have an 8 $\times$ 8\,mm square footprint and comprise alternating layers of copper and dielectric. Planar boards are modeled as a patterned signal layer over a ground plane, with optional cylindrical vias connecting metal layers. BGAs have additional 3D complexity from rounded solder balls mounted to the board's upper surface. Boards contain one or two ports from which the system can be excited or measured, each of which is terminated in a standard 50\,$\Omega$ load. Dielectrics are randomly sampled from materials including FR4 and Rogers RO4003C.

\subsection{Simulation}
\label{sec:simulation}

\begin{figure}[t]
\centering
\begin{subfigure}[b]{0.254\linewidth}
\includegraphics[width=\linewidth]{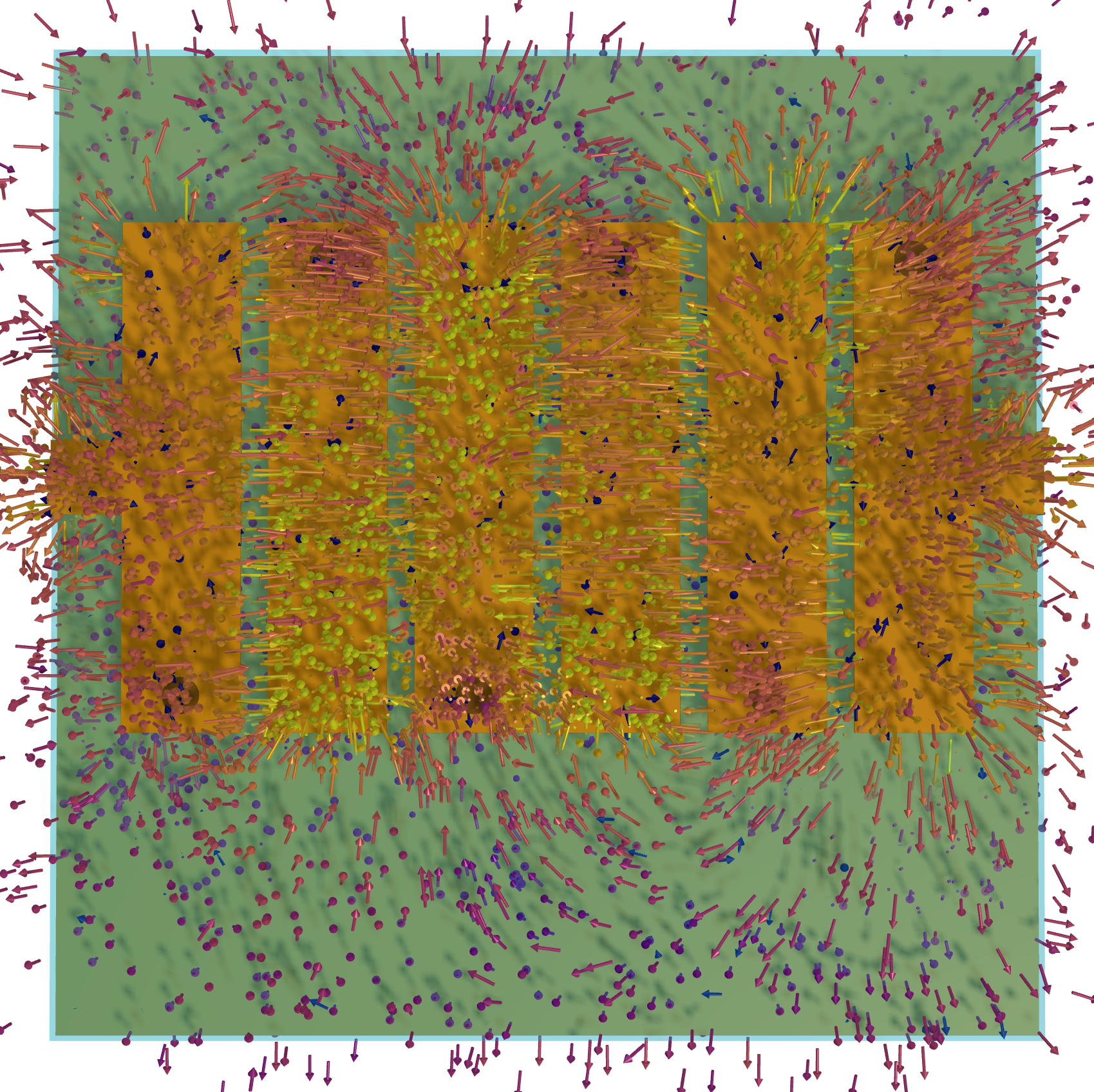}
\caption{}
\end{subfigure}\hfill
\begin{subfigure}[b]{0.701\linewidth}
\includegraphics[width=\linewidth]{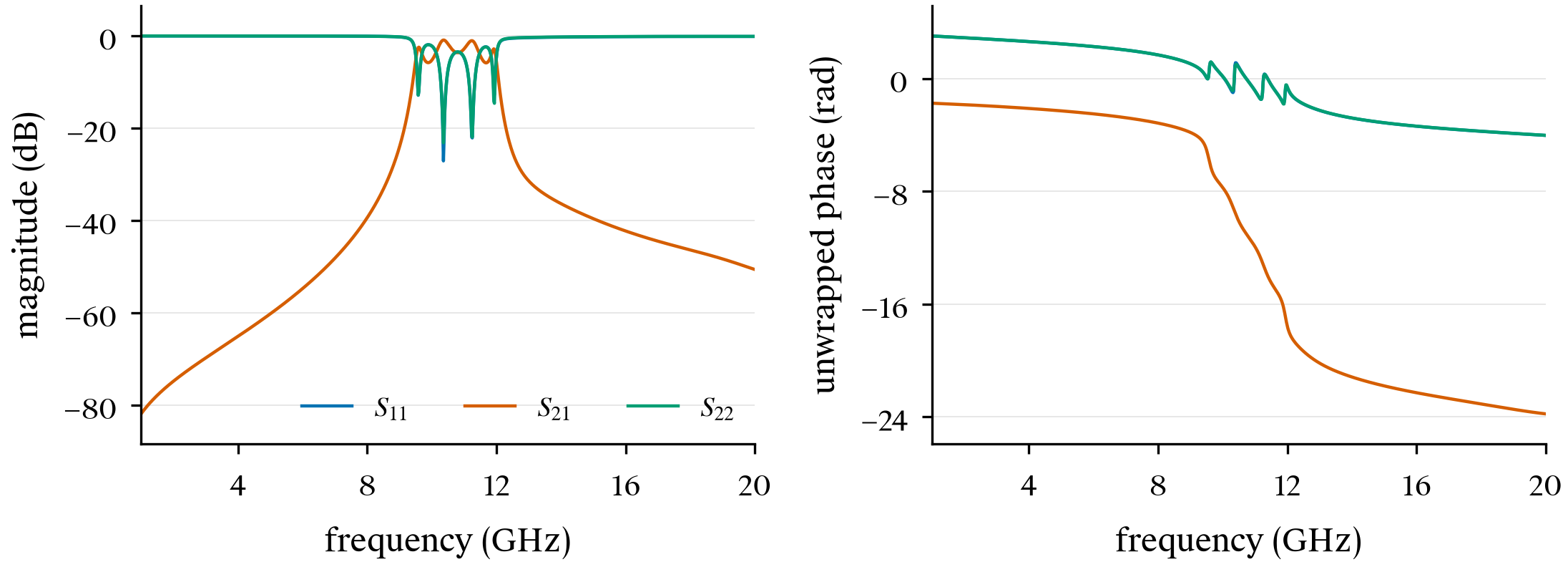}
\caption{}
\end{subfigure}
\caption{\textbf{Example simulation results.} A combline bandpass filter with via-grounded resonators. (a) Simulated complex $\mathbf{E}$ vectors at the 10k probe points, viewed from above at 11.26\,GHz with the first port excited, colored on the field's 5th--95th percentile magnitude. (b) The complex S-parameters across the 1--20\,GHz frequency range, as dB-scaled magnitude and unwrapped phase. On this symmetric filter $S_{11}$ lies almost exactly under $S_{22}$.}
\label{fig:simulation}
\end{figure}

We simulate each board using \emph{Palace}, an open-source FEM solver~\citep{palace2025}, with an adaptive sweep capped at 20 full solves per board within the 1 to 20\,GHz frequency range. From those solves, we obtain interpolated solves at 101 uniformly spaced frequencies from 1 to 20\,GHz. At each frequency, we store the complex S-parameter matrix for all ports and the near-field values given each excited port at 10,000 probe locations as prediction targets. Instead of sampling probe locations on a uniform grid, we dynamically sample a point cloud that is denser closer to metal regions of the board where the fields tend to be stronger, with a small share of points drawn through the conductor volumes. Figure~\ref{fig:simulation} shows the near-field and S-parameter targets for one simulated board.

\subsection{Model architecture}
\label{sec:arch}

\begin{figure}[t]
\centering
\includegraphics[width=\linewidth]{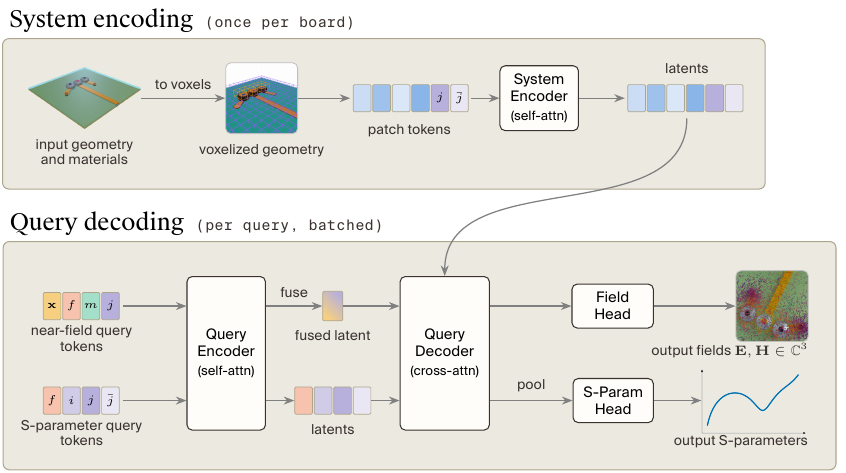}
\caption{\textbf{Model architecture.} A sparse voxel-patch encoder represents the system geometry and material composition; a shared query encoder and cross-attention decoder condition field or S-parameter predictions on that representation before task-specific output heads. Token labels: $\mathbf{x}$ query position, $f$ frequency, $m$ local material, $i$ receiving port, $j$ excited port, $\bar j$ passive ports.}
\label{fig:arch}
\end{figure}

Our model is a 340M-parameter transformer-based neural operator with an encoder-decoder architecture, detailed in \autoref{fig:arch}.

\paragraph{System encoder.}
The board is first voxelized at $256^3$ resolution ($\sim$31\,$\mu$m per voxel) so that each voxel is represented by a feature vector of values derived from that voxel's fractional occupancy and material properties (metal occupancy, overall occupancy, average relative permittivity, average loss tangent, whether it intersects a port, etc.). The domain is divided into $16^3$ patches, and patches containing only air are discarded, following Volt's occupancy-sparse tokenization~\citep{yilmaz2026volt}. We replace Volt's linear patch projection with a small convolutional stem that transforms each remaining patch into a token embedding. Typed port tokens representing the excited and passive ports are concatenated to the patches, and the whole sequence is passed through a transformer encoder with global self-attention to produce a sequence of latents.

\paragraph{Query encoder.}
The model can be queried by passing a sequence of typed tokens to a query encoder, where each type has a corresponding learned embedding. A \emph{near-field query} contains tokens for the probe location, excitation frequency, probe location material properties, and excited port identity. Note that including the material properties at the probe location allows us to specify the material at a higher granularity than is captured by the coarse voxelized system representation. An \emph{S-parameter query} contains tokens for the excitation frequency, the excited port, receiving port, and any passive ports not already captured by the excited and receiving ports. Both query sequences are passed through the same transformer encoder to produce a sequence of latents. The near-field latents are then collapsed into a single fused latent by a learned projection, while the S-parameter latents are kept separate to maintain the positional information of the individual port tokens.

\paragraph{Query decoder.}
Query latents then cross-attend to system latents using a transformer decoder, following the query-based interface of UPT~\citep{alkin2024upt}. Resulting S-parameter query latents are mean-pooled into a single latent. While the query encoder and decoder modules are shared across query types, queries do not interact with each other within a model forward pass. Instead, queries are parallelized along a batch dimension to allow for efficient inference of multiple simultaneous queries given a single cached system encoding.

\paragraph{Output heads.}
To produce final model outputs, the decoder output flows through either a field head or an S-parameter head, depending on the query type. The field head maps a decoded near-field latent to the 12 real components of $\mathbf{E},\mathbf{H}\in\mathbb{C}^3$ in physical units, together with a per-query log-scale parameter $\ell$ consumed by the loss. The S-parameter head applies a small MLP with a \emph{tanh} final activation function to produce the real and imaginary components of $S_{ij}(f)$, each bounded in $[-1,1]$.

\paragraph{Positions.}
All attention in both the encoders and the decoder uses relative 3D rotary position encoding (RoPE)~\citep{su2024roformer,heo2024ropevit} computed from continuous physical coordinates in meters, making the attention operations depend on relative metric displacement rather than absolute position.

\subsection{Training}
\label{sec:training}

\subsubsection{Loss function}
\label{sec:loss}

We train our model using a multi-task loss function $L$ that combines a near-field term $L_{\text{NF}}$ and S-parameter term $L_{\text{SP}}$,
\begin{equation}
L=L_{\text{NF}}+L_{\text{SP}},
\end{equation}
each component of which activates only for the task corresponding to the input query type. The S-parameter term is the complex MSE loss on the S-matrix column driven by the excited port $j$, averaged over the $N_i$ receiving ports and $N_f$ sampled frequencies of the board:
\begin{equation}
L_{\text{SP}}=\frac{1}{N_iN_f}\sum_{i=1}^{N_i}\sum_{f=1}^{N_f}\bigl\lvert\hat{S}_{ij}(f)-S_{ij}(f)\bigr\rvert^{2}.
\end{equation}

The near-field term is a heteroscedastic objective based on a multivariate Student-$t$ negative log-density, with impedance-normalized field targets:
\begin{equation}
\label{eq:loss}
\begin{aligned}
L_{\text{NF}}&=\operatorname{sg}\!\left(e^{\beta\ell}\right)\left[\frac{\nu+d}{2}\,\log\!\left(1+\frac{\lVert\mathbf{r}\rVert^{2}e^{-\ell}}{\nu}\right)+\frac{d}{2}\,\ell\right],\qquad d=12, \qquad \beta=0.5,
\\
\mathbf{r}&=\frac{1}{E_{\text{ref}}}\left[\hat{\mathbf{E}}-\mathbf{E},\ \eta_0(\hat{\mathbf{H}}-\mathbf{H})\right]\in\mathbb{R}^{12},
\end{aligned}
\end{equation}
where $\mathbf{r}$ concatenates the real and imaginary components of the complex 3D electric and magnetic fields. The remaining terms are constructed as follows:
\begin{itemize}
\item \textbf{The bracketed expression} contains the residual and scale-matrix terms of an isotropic multivariate Student-$t$ negative log-density over $d$ dimensions, with scale matrix $e^{\ell}\mathbf{I}$ and tail parameter $\nu$.
\item \textbf{The learned $\ell$} parameterizes the scale-matrix diagonal in log space and is inspired by the heteroscedastic-regression formulation of \citet{kendall2017what}. Instead of fitting $\ell$ globally, we make it a per-input prediction of the network.
\item \textbf{The $\operatorname{sg}(e^{\beta\ell})$ prefactor}, where $\operatorname{sg}(\cdot)$ denotes stop-gradient, follows the $\beta$-NLL weighting of \citet{seitzer2022pitfalls}. We apply this weighting to our field objective to prevent scale estimation from degrading mean estimation, and adopt their recommended value of $\beta=0.5$.
\item \textbf{The learned $\nu$} is parameterized as $\nu=2+\operatorname{softplus}(\tilde{\nu})$, which enforces $\nu>2$ and hence finite variance; $\tilde{\nu}$ is a learned global scalar. We compare alternatives in Appendix~\ref{app:loss}.
\item \textbf{The scaling of $\mathbf{r}$ by $E_{\text{ref}}$ and $\eta_0$} is standard physics-based non-dimensionalization. We use the free-space wave impedance $\eta_0=376.73\,\Omega$ to put $\mathbf{E}$ and $\mathbf{H}$ on a common footing through $|\mathbf{E}|=\eta_0|\mathbf{H}|$, and $E_{\text{ref}}=125$\,V/m to represent a 1\,V excitation over the 8\,mm board scale and yield unitless residuals near 1.
\end{itemize}

\subsubsection{Optimization}
\label{sec:optimization}

We train with AdamW~\citep{loshchilov2019adamw} at a base learning rate of $5\times10^{-4}$ under $\mu$P width scaling~\citep{yang2021tensor}, with no weight decay, gradient clipping at 1.0, and bf16 mixed precision. We apply a warmup-stable-decay schedule~\citep{hagele2024scaling}: 3{,}000 warmup steps, a stable phase at the peak rate, and a decay to zero over the final 10\% of the run. Each optimizer step processes a global batch of 128 boards, sampling 512 field query positions and 8 frequencies per board. Training runs for 130{,}000 steps, about 72 epochs over the training dataset. To avoid exact-instance repeats across multiple epochs, we apply 90-degree in-plane rotations, reflections, and sub-patch translations pre-voxelization to every training example as a form of geometric augmentation.

\subsection{Evaluation suite: EMVal}
\label{sec:emval}

We introduce \texttt{EMVal}, a benchmark suite to evaluate the performance of foundation models for time-harmonic electromagnetic behavior. The suite consists of two tracks: \texttt{EMVal-NF}, for evaluating near-field predictions (the primary target of an electromagnetic foundation model), and \texttt{EMVal-SP}, for evaluating S-parameter predictions (a downstream task). Each track consists of several metrics defined at the level of a board, so we average each board-level metric across all boards to compute a dataset-level metric. Appendix~\ref{app:metrics} relates these metrics to those used in prior EM surrogate work. We estimate 95\% confidence intervals by resampling boards with replacement 1{,}000 times and taking the 2.5th and 97.5th percentiles of the bootstrap distribution as the lower and upper bounds. To assess generalization performance, we split the evaluation dataset by geometry into two subsets, \emph{in-distribution (ID)} and \emph{out-of-distribution (OOD)}, where OOD examples are generated from design families completely excluded from the training set. In all cases, a lower metric value is better, with 0 being the best possible score on each metric.

\paragraph{EMVal-NF.}
Given a board excited at port $j$ with frequency $f$, let $\mathbf{E}_{jfp}\in\mathbb{C}^3$ be the true electric field vector at probe $p$. Likewise, let $\hat{\mathbf{E}}_{jfp}$ be the predicted electric field vector (with equivalent $\mathbf{H}$ and $\hat{\mathbf{H}}$ for the magnetic field). We define the board's \emph{global relative $L_2$ electric field error} over all excited ports, frequencies, and probe locations as:
\begin{equation}
\relL(\mathbf{E}) = \frac{\sqrt{\sum_{jfp} \lVert \hat{\mathbf{E}}_{jfp}-\mathbf{E}_{jfp}\rVert_2^{2}}}{\sqrt{\sum_{jfp} \lVert \mathbf{E}_{jfp}\rVert_2^{2}}}.
\end{equation}
Because the numerator sums squared absolute errors, this metric is dominated by regions where the true field is large. We also define the board's \emph{local-$q_{50}$ electric field error} by normalizing each probe's prediction error by the magnitude of its true field, then taking the median over probes,
\begin{equation}
\text{local-}q_{50}(\mathbf{E})=\operatorname{median}_{jfp}(e_{jfp}), \qquad e_{jfp}=\frac{\lVert\hat{\mathbf{E}}_{jfp}-\mathbf{E}_{jfp}\rVert_2}{\lVert\mathbf{E}_{jfp}\rVert_2}.
\end{equation}
By normalizing per probe, this metric prevents outlier probes from dominating the score, allowing low-magnitude fields to matter just as much as high-magnitude fields.

\paragraph{EMVal-SP.}
Given a board, let $S_{ijf} \in \mathbb{C}$ be the true complex S-parameter for receiving port $i$, excited port $j$, and frequency $f$. Let $\hat S_{ijf} \in \mathbb{C}$ be the prediction and $N$ be the number of $(i,j,f)$ entries. We define the board's \emph{S-parameter real-and-imaginary RMSE} as:
\begin{equation}
\text{riRMSE} = \sqrt{\frac{1}{2N}\sum_{ijf}\Bigl[\bigl(\operatorname{Re}(\hat S_{ijf}-S_{ijf})\bigr)^{2} + \bigl(\operatorname{Im}(\hat S_{ijf}-S_{ijf})\bigr)^{2}\Bigr]},
\end{equation}
where the $2N$ counts the real and imaginary parts of each complex entry as two separate dimensions. Writing magnitude in dB as $M=20\log_{10}|S|$ (and prediction $\hat M = 20\log_{10}|\hat S|$), we also define the board's \emph{S-parameter magnitude weighted-MAE} as:
\begin{equation}
\text{mag-wMAE}=\frac{\sum_{ijf} w_{ijf}\,\lvert \hat M_{ijf}-M_{ijf}\rvert}{\sum_{ijf} w_{ijf}}, \qquad w_{ijf}=\sigma\!\left(\frac{M_{ijf}-N_0}{\tau}\right),
\end{equation}
where $\sigma$ is the logistic sigmoid, $N_0=-20\ \text{dB}$ is its midpoint, and $\tau=2\ \text{dB}$ controls the transition width. This metric prioritizes aspects of S-parameter curves that engineers care most about by measuring magnitude error on a logarithmic scale and largely ignoring errors where the magnitude is very small.

\subsection{Experimental comparisons}
\label{sec:comparisons}

\paragraph{Field supervision.} To assess whether 3D field supervision improves downstream task performance compared to supervising on that task alone, we compare our main jointly-trained model to an equivalent model trained on only the S-parameter targets of the full training set, all other aspects of the model architecture and optimization held equal.

\paragraph{Transfer to a new target.} To test whether the pretrained model reduces the amount of labeled data required to learn a related task, we fine-tune it on a target it was never trained on: resonance. We define a board as resonant at port $i$ when the minimum of $\lvert S_{ii}\rvert$ over the 1--20\,GHz band is below $-10$\,dB and away from the band edges; the target is whether the board is resonant at that port and, if so, the frequency of that minimum. A new learned query token, decoded with the port token through the existing decoder, feeds a new two-output head trained with a binary cross-entropy on presence and, on resonant entries only, an L1 loss on the resonant frequency divided by 20\,GHz, predicted through a sigmoid. We fine-tune all weights of the joint and S-only models on $N\in\{128, 512, 2048, 8192\}$ boards, drawn from the pretraining families, at a learning rate of $5\times10^{-5}$ (one tenth the pretraining learning rate) with three random seeds. We train the same architecture from scratch at 340M and 52M parameters on the same boards, for a fixed 3{,}000 to 24{,}000 steps growing with $N$, at $10^{-4}$ (determined by a short learning rate sweep). Each run is scored at its checkpoint with the lowest validation loss on 400 further boards from the training families, and tested on the 2{,}000 OOD boards. We report the AUROC of the predicted presence probability, which does not depend on a decision threshold (0.5 is chance; unlike our other metrics, higher is better), and the mean absolute error of the resonant frequency over truly resonant entries; Appendix~\ref{app:transfer} also gives F1. We count training compute as optimizer steps times the FLOPs per step at a global batch of 128 boards.

\paragraph{Component ablations.} We also run an ablation study to assess the impact of each of our main modeling decisions. We train a collection of $\sim$52M-parameter models on a reduced dataset of 10k boards, running three training seeds per variant. A $2\times2$ loss-and-scaling grid compares the Student-$t$ objective with MSE and impedance-based scaling with component-wise z-score scaling. The position ablation replaces continuous relative RoPE with absolute multiband Fourier position features. The backbone ablation replaces the sparse transformer geometry encoder with a residual 3D CNN backbone matched to within 10\% in parameter count.

\paragraph{Architecture comparison.} Additionally, we perform an architecture comparison using the same 10k-board field-only dataset, which compares a scaled-down version of our model against GINO~\citep{li2023gino} and Transolver~\citep{wu2024transolver}, all at $\sim$52M parameters each. GINO maps the mesh-vertex point cloud to a regular latent grid with an input graph operator, processes the grid with a 3D Fourier neural operator, and maps the result to the requested field-query coordinates with an output graph operator. Transolver instead predicts on its input point set, so for each sampled frequency we concatenate the mesh vertices and field-query points into a single point cloud, condition the Physics-Attention layers on frequency, and apply the field head only at the query points. Both baselines receive material and excited-port information; Appendix~\ref{app:operator-details} gives the full adaptations and configurations.

\subsection{Computational resources}
\label{sec:compute}

The jointly supervised and S-parameter-only models were trained on 32 NVIDIA L40S GPUs (48\,GB each) for 72 and 53 hours, respectively, totaling $\sim$4{,}000 GPU-hours. The component ablations, including the objective tests in Appendix~\ref{app:loss}, used four NVIDIA A10G GPUs (24\,GB each) per run and required $\sim$1{,}500 GPU-hours. The architecture comparison used four GPUs per run (A10G; L40S for Transolver) and required $\sim$800 GPU-hours, and the transfer study required $\sim$1{,}200 GPU-hours, mostly on A10G GPUs. Generating the $\sim$250k-example simulation corpus on single-A10G workers required an additional $\sim$25{,}000 GPU-hours.

\section{Results}
\label{sec:results}

\subsection{Fields improve S-parameter generalization}

Table~\ref{tab:bigmodel} reports the main 340M-parameter comparison. On \texttt{EMVal-NF}, the jointly supervised model obtains in-distribution relative $L_2$ errors of 0.206 for $\mathbf{E}$ and 0.181 for $\mathbf{H}$, which increase to 0.329 and 0.316 on held-out design families; Appendix~\ref{app:example-prediction} presents one example held-out prediction. On \texttt{EMVal-SP}, field supervision slightly increases in-distribution S-parameter error, while reducing out-of-distribution riRMSE from 0.153 to 0.102 and mag-wMAE from 0.940 to 0.489\,dB. Appendix~\ref{app:breakdown} breaks the out-of-distribution S-parameter results down by family and by true magnitude.

\begin{table}[t]
\caption{\textbf{Main results.} Joint field and S-parameter supervision versus S-parameter-only supervision for 340M-parameter models trained on 250k boards. Values are means over boards; parentheses give 95\% bootstrap confidence intervals. Statistically significant OOD improvements are bold, and the jointly supervised model is shaded.}
\label{tab:bigmodel}
\centering
\scriptsize
\setlength{\tabcolsep}{3pt}
\resizebox{\linewidth}{!}{%
\begin{tabular}{lcccc|cc}
\toprule
& \multicolumn{4}{c|}{\texttt{EMVal-NF}} & \multicolumn{2}{c}{\texttt{EMVal-SP}}\\
\cmidrule(lr){2-5}\cmidrule(lr){6-7}
Model & \relL{} $\mathbf{E}$~$\downarrow$ & \relL{} $\mathbf{H}$~$\downarrow$ & $q_{50}$ $\mathbf{E}$~$\downarrow$ & $q_{50}$ $\mathbf{H}$~$\downarrow$ & riRMSE~$\downarrow$ & mag-wMAE (dB)~$\downarrow$\\
\midrule
\multicolumn{7}{l}{\emph{ID}}\\
\rowcolor{gray!12}
\metricrowstrut Ours, field + S & \msci{0.206}{0.202}{0.210} & \msci{0.181}{0.177}{0.186} & \msci{0.234}{0.230}{0.238} & \msci{0.260}{0.255}{0.264} & \msci{0.061}{0.059}{0.063} & \msci{0.457}{0.441}{0.474}\\
\metricrowstrut Ours, S only & -- & -- & -- & -- & \msci{0.060}{0.057}{0.062} & \msci{0.437}{0.420}{0.455}\\
\midrule
\multicolumn{7}{l}{\emph{OOD}}\\
\rowcolor{gray!12}
\metricrowstrut Ours, field + S & \msci{0.329}{0.321}{0.336} & \msci{0.316}{0.307}{0.324} & \msci{0.289}{0.285}{0.294} & \msci{0.319}{0.315}{0.324} & \textbf{\msci{0.102}{0.098}{0.105}} & \textbf{\msci{0.489}{0.468}{0.512}}\\
\metricrowstrut Ours, S only & -- & -- & -- & -- & \msci{0.153}{0.148}{0.157} & \msci{0.940}{0.899}{0.979}\\
\bottomrule
\end{tabular}}
\end{table}

\subsection{Transfer to a new target}
\label{sec:transfer-results}

\begin{figure}[!b]
\centering
\includegraphics[width=\linewidth]{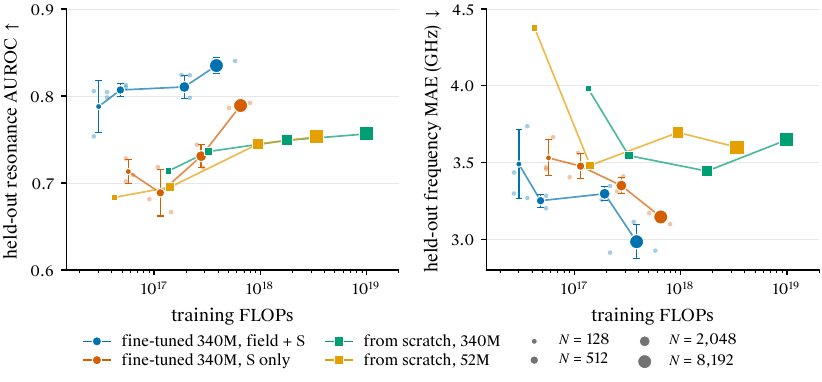}
\caption{\textbf{Transfer quality against compute.} Held-out resonance AUROC (left) and frequency MAE (right) against training FLOPs to the selected checkpoint; fine-tuning FLOPs exclude pretraining. AUROC of 0.5 is chance, and always predicting the 10.5\,GHz band center gives a frequency MAE of 3.45\,GHz. Fine-tuned: faint points are seeds, large points the three-seed mean $\pm$ one standard deviation. From scratch: one seed. Marker size grows with $N$.}
\label{fig:transfer-compute}
\end{figure}

Figure~\ref{fig:transfer-compute} plots the held-out results of the transfer study against training compute, and Table~\ref{tab:transfer} in Appendix~\ref{app:transfer} gives their values. Fine-tuning the jointly pretrained model separates resonant from non-resonant entries better than training on the target directly at every $N$ from 128 to 8{,}192 boards, with far less compute: its mean AUROC is about 0.8, against at most 0.76 from scratch. With 128 boards it already exceeds the best from-scratch run (340M parameters, 8{,}192 boards), which used 64 times as many boards and about 330 times more compute. S-only pretraining transfers less: fine-tuning the S-only model is no better than training from scratch until $N = 8{,}192$. The jointly pretrained model also has the lowest frequency error at every $N$, falling to 2.98\,GHz at 8{,}192 boards.

\subsection{Component ablations}

Table~\ref{tab:ablations} isolates the effects of the field objective, position encoding, and geometry backbone in our small-scale ablation study.

\paragraph{Loss and target scaling.}
The na\"ive combination of MSE and per-component z-scoring performs poorly across all in-distribution metrics, with global relative errors near 1 and local-$q_{50}$ errors above 4. Impedance scaling provides the dominant improvement: holding MSE fixed, it reduces global relative error to 0.264 for $\mathbf{E}$ and 0.234 for $\mathbf{H}$ and substantially improves both S-parameter metrics. However, it does not fully resolve local field prediction; the corresponding $q_{50}$ errors remain 0.769 and 0.971, with $\mathbf{H}$ particularly close to the zero-prediction baseline. Replacing MSE with the heteroscedastic Student-$t$ objective recovers much of this remaining local accuracy, reducing the $q_{50}$ errors to 0.406 and 0.509 while retaining comparable global and downstream performance. The tradeoff persists on held-out families: impedance-scaled MSE achieves lower global relative errors and slightly better S-parameter metrics, whereas the Student-$t$ objective substantially reduces the $q_{50}$ errors, from 0.781 and 0.940 to 0.529 and 0.655. We therefore use the Student-$t$ objective by default: although MSE performs better on global relative error, Student-$t$ gives substantially lower error at the typical probe, which better reflects the model's arbitrary-location query setting. We compare alternatives to the Student-$t$ form in Appendix~\ref{app:loss}.

\paragraph{Position encoding.}
Replacing relative 3D RoPE with absolute positions degrades every metric in both evaluation tiers. In distribution, for example, electric-field relative error increases from 0.274 to 0.642 and S-parameter riRMSE increases from 0.065 to 0.206.

\paragraph{Backbone.}
The matched CNN and transformer backbones perform similarly in distribution, while the transformer is better on every metric in the OOD evaluation.

\begin{table}[t]
\caption{\textbf{Component ablations.} Results for 52M-parameter models trained on 10k boards; mean $\pm$ standard deviation over three seeds. Best values are bold, second-best values are underlined, and the default configuration is shaded.}
\label{tab:ablations}
\centering
\scriptsize
\setlength{\tabcolsep}{2pt}
\renewcommand{\arraystretch}{1.05}
\resizebox{\linewidth}{!}{%
\begin{tabular}{lcccc|cc}
\toprule
& \multicolumn{4}{c|}{\texttt{EMVal-NF}} & \multicolumn{2}{c}{\texttt{EMVal-SP}}\\
\cmidrule(lr){2-5}\cmidrule(lr){6-7}
Variant & \relL{} $\mathbf{E}$~$\downarrow$ & \relL{} $\mathbf{H}$~$\downarrow$ & $q_{50}$ $\mathbf{E}$~$\downarrow$ & $q_{50}$ $\mathbf{H}$~$\downarrow$ & riRMSE~$\downarrow$ & mag-wMAE (dB)~$\downarrow$\\
\midrule
\multicolumn{7}{l}{\emph{ID}}\\
\rowcolor{gray!12}
default & \underline{\pmv{0.274}{0.002}} & \underline{\pmv{0.252}{0.002}} & \textbf{\pmv{0.406}{0.009}} & \textbf{\pmv{0.509}{0.006}} & \textbf{\pmv{0.065}{0.003}} & \underline{\pmv{0.468}{0.008}}\\
MSE, impedance scale & \textbf{\pmv{0.264}{0.013}} & \textbf{\pmv{0.234}{0.012}} & \pmv{0.769}{0.015} & \pmv{0.971}{0.036} & \underline{\pmv{0.068}{0.022}} & \textbf{\pmv{0.420}{0.068}}\\
MSE, z-score & \pmv{0.993}{0.001} & \pmv{1.003}{0.001} & \pmv{5.787}{0.301} & \pmv{4.186}{0.604} & \pmv{0.466}{0.009} & \pmv{7.183}{0.352}\\
Student-$t$, z-score & \pmv{0.959}{0.055} & \pmv{1.000}{0.000} & \pmv{1.002}{0.028} & \pmv{1.014}{0.004} & \pmv{0.501}{0.005} & \pmv{8.192}{0.429}\\
absolute positions & \pmv{0.642}{0.023} & \pmv{0.598}{0.010} & \pmv{0.732}{0.019} & \pmv{0.913}{0.031} & \pmv{0.206}{0.017} & \pmv{2.523}{0.433}\\
CNN backbone & \pmv{0.278}{0.011} & \pmv{0.267}{0.015} & \underline{\pmv{0.423}{0.010}} & \underline{\pmv{0.536}{0.012}} & \pmv{0.082}{0.007} & \pmv{0.528}{0.020}\\
\midrule
\multicolumn{7}{l}{\emph{OOD}}\\
\rowcolor{gray!12}
default & \underline{\pmv{0.401}{0.006}} & \underline{\pmv{0.411}{0.005}} & \textbf{\pmv{0.529}{0.003}} & \textbf{\pmv{0.655}{0.005}} & \underline{\pmv{0.133}{0.004}} & \underline{\pmv{0.817}{0.055}}\\
MSE, impedance scale & \textbf{\pmv{0.371}{0.015}} & \textbf{\pmv{0.374}{0.015}} & \pmv{0.781}{0.015} & \pmv{0.940}{0.010} & \textbf{\pmv{0.128}{0.014}} & \textbf{\pmv{0.762}{0.071}}\\
MSE, z-score & \pmv{0.989}{0.005} & \pmv{1.000}{0.001} & \pmv{3.146}{0.404} & \pmv{2.347}{0.179} & \pmv{0.392}{0.002} & \pmv{4.697}{0.113}\\
Student-$t$, z-score & \pmv{0.984}{0.018} & \pmv{1.000}{0.000} & \pmv{0.999}{0.002} & \pmv{1.001}{0.000} & \pmv{0.398}{0.002} & \pmv{4.900}{0.116}\\
absolute positions & \pmv{0.761}{0.021} & \pmv{0.791}{0.014} & \pmv{0.787}{0.020} & \pmv{0.895}{0.008} & \pmv{0.303}{0.016} & \pmv{2.947}{0.222}\\
CNN backbone & \pmv{0.473}{0.049} & \pmv{0.478}{0.048} & \underline{\pmv{0.596}{0.027}} & \underline{\pmv{0.735}{0.038}} & \pmv{0.165}{0.017} & \pmv{1.139}{0.078}\\
\bottomrule
\end{tabular}}
\end{table}

\subsection{Architecture comparison}

Table~\ref{tab:operator} compares field-only models under a common training and evaluation protocol. Our model outperforms both GINO and Transolver on every metric in both evaluation tiers. Transolver's global errors remain close to the zero-prediction baseline, especially out of distribution, and its local errors exceed 1, indicating that it struggles to learn the field mapping under this protocol.

\begin{table}[t]
\caption{\textbf{Architecture comparison.} Field-only results for our model, GINO, and Transolver at 52M parameters and 10k training boards; mean $\pm$ standard deviation over three seeds. Best values are bold, second-best values are underlined, and our model is shaded.}
\label{tab:operator}
\centering
\small
\begin{tabular}{lcccc}
\toprule
Model & \relL{} $\mathbf{E}$~$\downarrow$ & \relL{} $\mathbf{H}$~$\downarrow$ & $q_{50}$ $\mathbf{E}$~$\downarrow$ & $q_{50}$ $\mathbf{H}$~$\downarrow$\\
\midrule
\multicolumn{5}{l}{\emph{ID}}\\
\rowcolor{gray!12}
Ours, field-only & \textbf{\pmv{0.387}{0.033}} & \textbf{\pmv{0.377}{0.033}} & \textbf{\pmv{0.838}{0.055}} & \textbf{\pmv{0.925}{0.039}}\\
GINO & \underline{\pmv{0.449}{0.002}} & \underline{\pmv{0.450}{0.003}} & \underline{\pmv{1.041}{0.059}} & \underline{\pmv{1.043}{0.015}}\\
Transolver & \pmv{0.842}{0.050} & \pmv{0.894}{0.088} & \pmv{1.703}{0.289} & \pmv{1.468}{0.280}\\
\midrule
\multicolumn{5}{l}{\emph{OOD}}\\
\rowcolor{gray!12}
Ours, field-only & \textbf{\pmv{0.567}{0.046}} & \textbf{\pmv{0.563}{0.048}} & \textbf{\pmv{0.873}{0.038}} & \textbf{\pmv{0.987}{0.025}}\\
GINO & \underline{\pmv{0.616}{0.012}} & \underline{\pmv{0.619}{0.013}} & \underline{\pmv{1.020}{0.027}} & \underline{\pmv{1.028}{0.009}}\\
Transolver & \pmv{0.905}{0.025} & \pmv{0.976}{0.072} & \pmv{1.217}{0.162} & \pmv{1.164}{0.075}\\
\bottomrule
\end{tabular}
\end{table}

\subsection{Inference cost}
\label{sec:inference}
On one NVIDIA A10G at batch size 1, the 340M joint model predicts a board's S-parameters for all ports at 101 frequencies in 0.13\,s with 2.9\,GB of peak GPU memory, and its fields at 10{,}000 probes for one frequency and one excited port in 0.27\,s with 3.5\,GB. Our Palace simulations take a median of 275\,s for meshing and the adaptive sweep on the same GPU, about 2{,}100 times longer than the S-parameter prediction, with 7.9\,GB of peak GPU memory.

\section{Discussion}
\label{sec:discussion}

Our studies show that 3D field supervision can improve S-parameter prediction even though S-parameters have a dedicated output head. The effect is small in distribution but substantial on held-out design families, suggesting that joint field prediction encourages the shared system encoder to capture electromagnetic behavior that transfers across geometry families rather than fitting only the S-parameter curves of the training families. The transfer study suggests that pretraining can greatly reduce the simulations and compute needed to learn a new target. With 128 labeled boards, the fine-tuned model detects resonance on held-out families better than from-scratch models trained on up to 64 times as many, and its fine-tuning uses about 330 times less compute than the best of them.

The ablations show that learning the challenging distributions of electric and magnetic fields depends critically on both the training objective and the representation of the physical problem. Impedance scaling preserves the physical relationship between the field targets, the heteroscedastic objective improves the typical probe where MSE favors high-magnitude regions, and relative coordinates make attention depend on relative displacement.

Because the model predicts S-parameters about 2{,}100 times faster than simulation, it can be used where simulation is too slow for practical use, such as screening thousands of candidates or running inside a design optimizer, with full-wave simulation kept for final verification.

\section{Limitations}
\label{sec:limitations}

Our OOD evaluation varies geometry family only within a bounded domain of PCB and package structures; it does not establish generalization to new material systems, substantially different electrical scales, or higher frequencies.

\texttt{EMVal} currently evaluates near fields and S-parameters, but not other quantities of practical interest such as far-field radiation or task-specific design objectives. Future work should expand both the data distribution and \texttt{EMVal} along these axes.

\section{Conclusion}
\label{sec:conclusion}

We introduced, to our knowledge, the first foundation model for complex 3D time-harmonic electromagnetic systems that jointly predicts complex electric and magnetic fields and S-parameters, together with a large procedurally generated simulation corpus and \texttt{EMVal}, a benchmark suite for both output modalities. Field supervision improves S-parameter prediction most strongly on held-out geometry families, while our ablations identify impedance-aware target scaling, a heteroscedastic field objective, and relative spatial encoding as important ingredients for accurate complex-field prediction. The pretrained model also transfers to a new target, resonance detection, outperforming training from scratch with far fewer labeled boards. Together with gains over established neural-operator baselines, these results support a path toward reusable learned models of electromagnetic behavior.

\section*{AI use statement}
We used Claude Code and Codex to assist with experimental design, code implementation, training-run management, preliminary analysis of experimental results, literature surveys, and editing the manuscript for clarity and style. The authors reviewed all AI-assisted designs, code, and analyses for correctness and performed the final analyses themselves. The authors wrote most of the manuscript by hand and take responsibility for its final content.

\section*{Reproducibility statement}
Section~\ref{sec:dataset} describes dataset construction. Section~\ref{sec:methods} describes the model and training objectives. The experimental results report evaluation metrics and ablation settings. The appendices provide additional implementation and training details, including the design families by device type with board counts (Appendix~\ref{app:families}), the full model configuration (Appendix~\ref{app:config}), and the neural-operator baseline implementations (Appendix~\ref{app:operator-details}).

\bibliographystyle{plainnat}
\bibliography{lit_review/references}

\clearpage
\appendix

\section{Example model prediction}
\label{app:example-prediction}

\begin{figure}[p]
\centering
\hspace*{-0.0754\linewidth}%
\begin{subfigure}[b]{0.089\linewidth}%
\includegraphics[width=\linewidth]{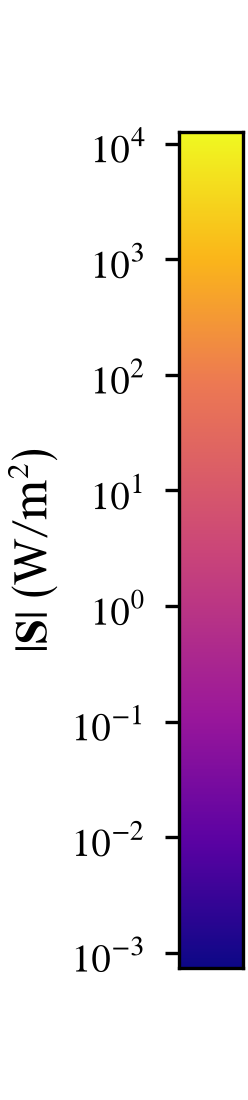}
\caption*{}
\end{subfigure}\hspace{0.0123\linewidth}%
\begin{subfigure}[b]{0.3205\linewidth}%
\includegraphics[width=\linewidth]{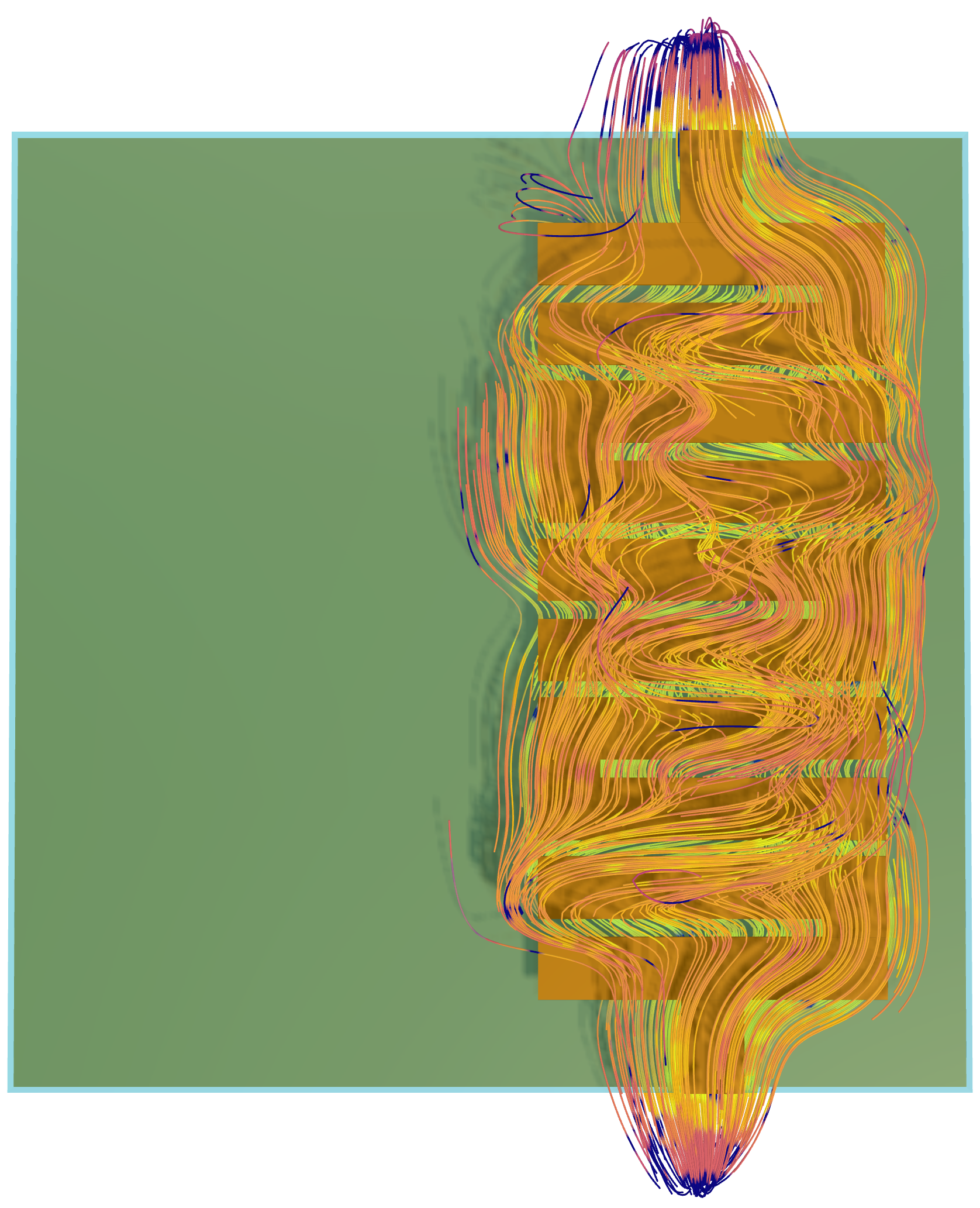}
\caption{Simulated}
\end{subfigure}\hspace{0.1525\linewidth}%
\begin{subfigure}[b]{0.3205\linewidth}%
\includegraphics[width=\linewidth]{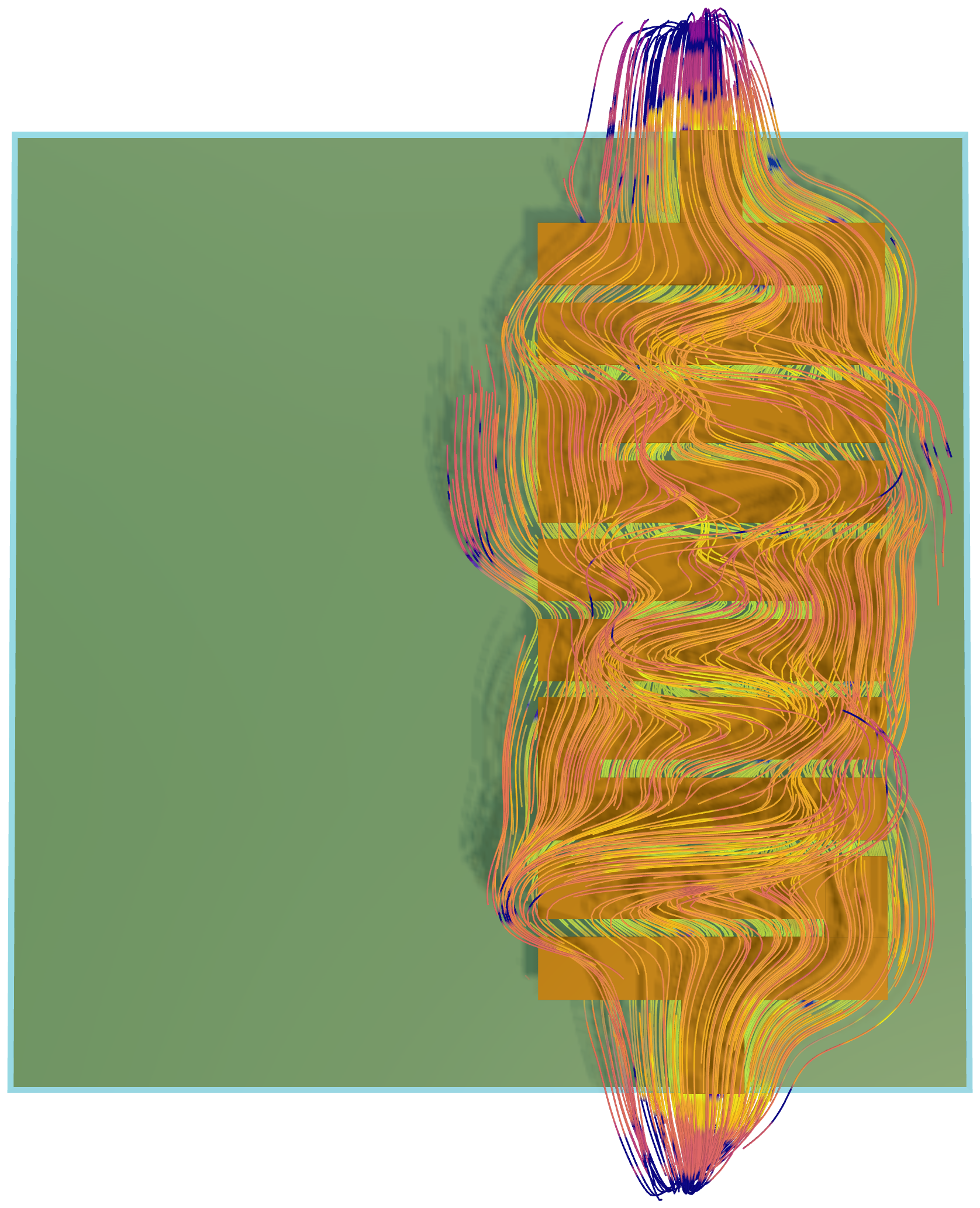}
\caption{Predicted}
\end{subfigure}

\vspace{2mm}
\begin{subfigure}[b]{0.47\linewidth}
\includegraphics[width=\linewidth]{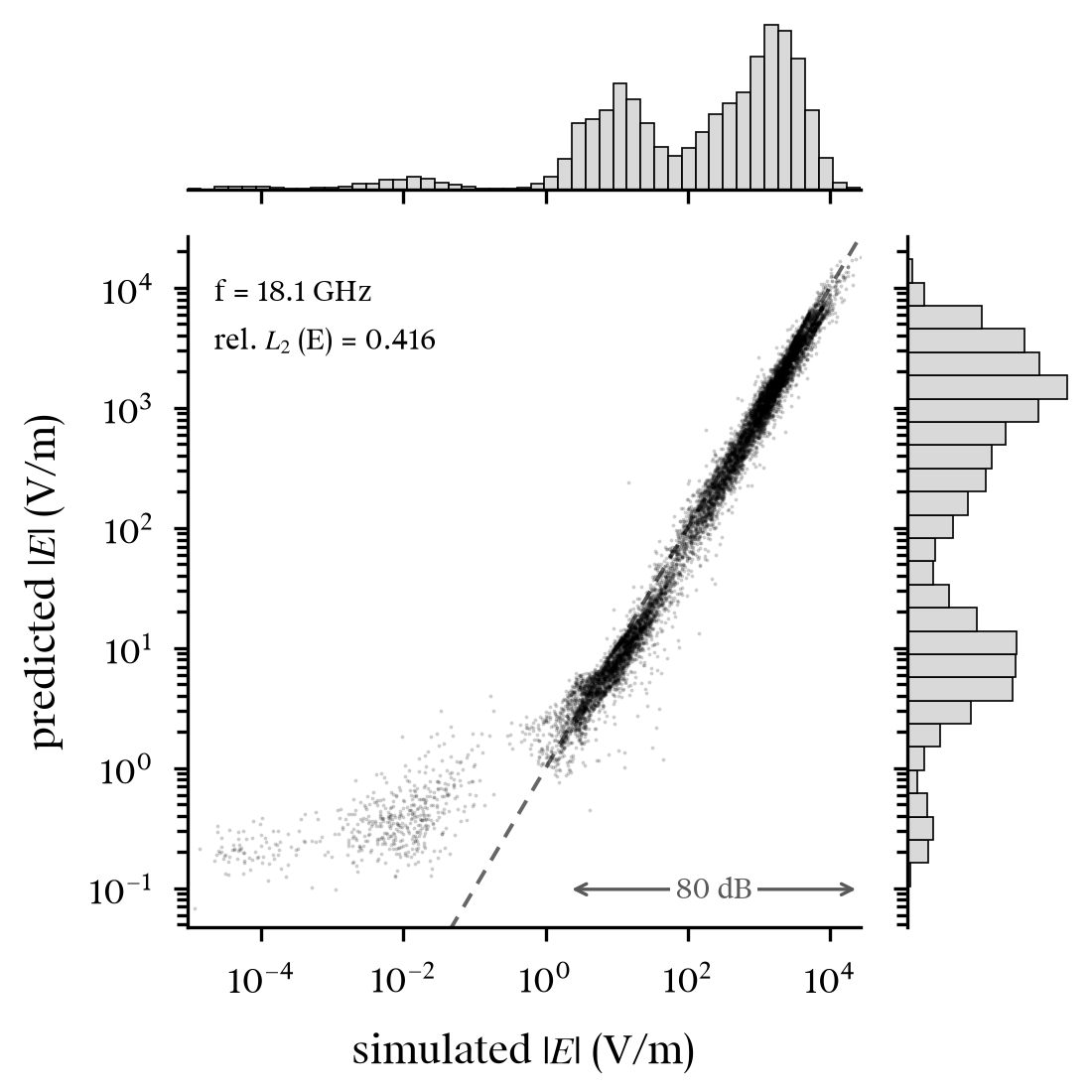}
\caption{}
\end{subfigure}\hspace{0.02\linewidth}
\begin{subfigure}[b]{0.47\linewidth}
\includegraphics[width=\linewidth]{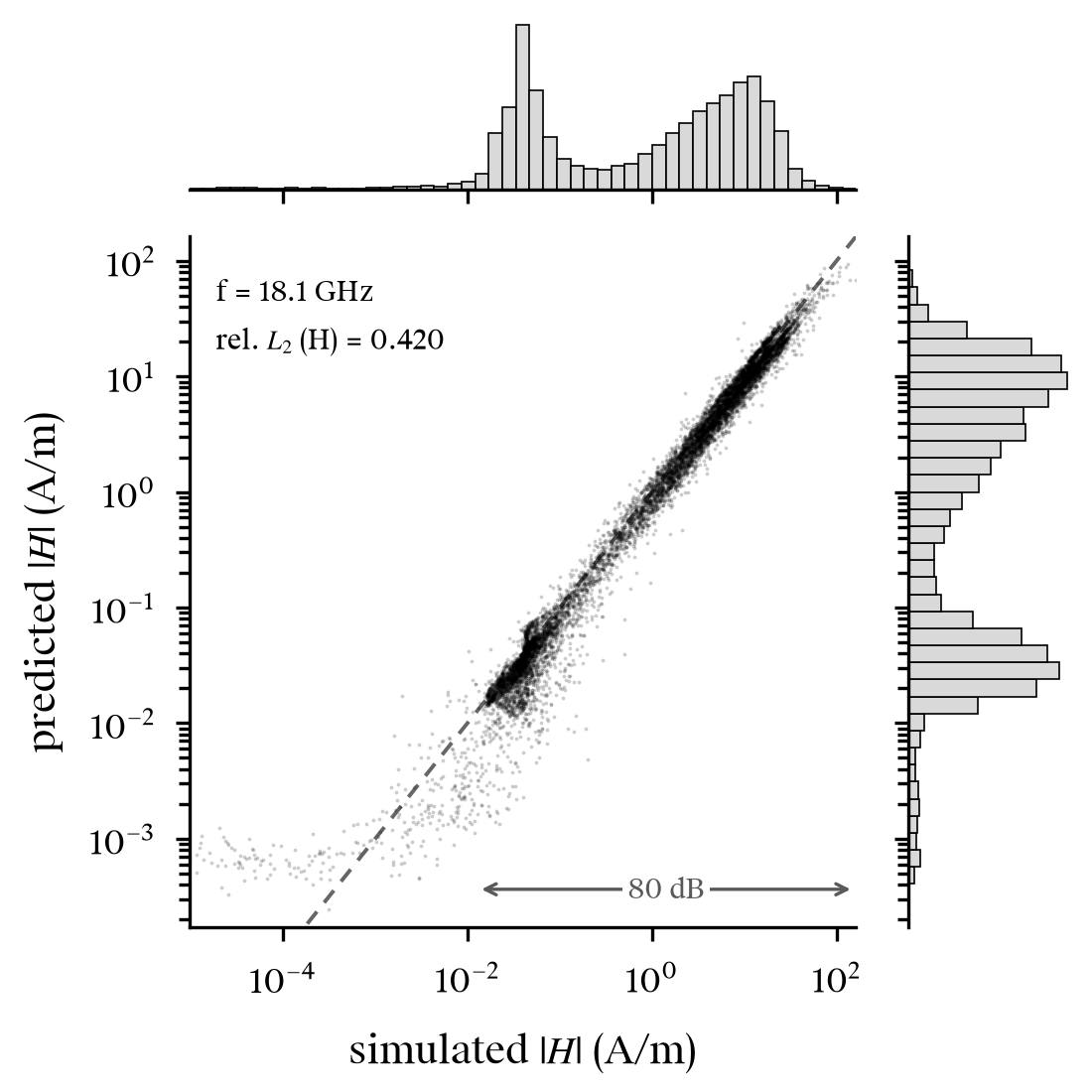}
\caption{}
\end{subfigure}

\vspace{2mm}
\begin{subfigure}[b]{0.47\linewidth}
\includegraphics[width=\linewidth]{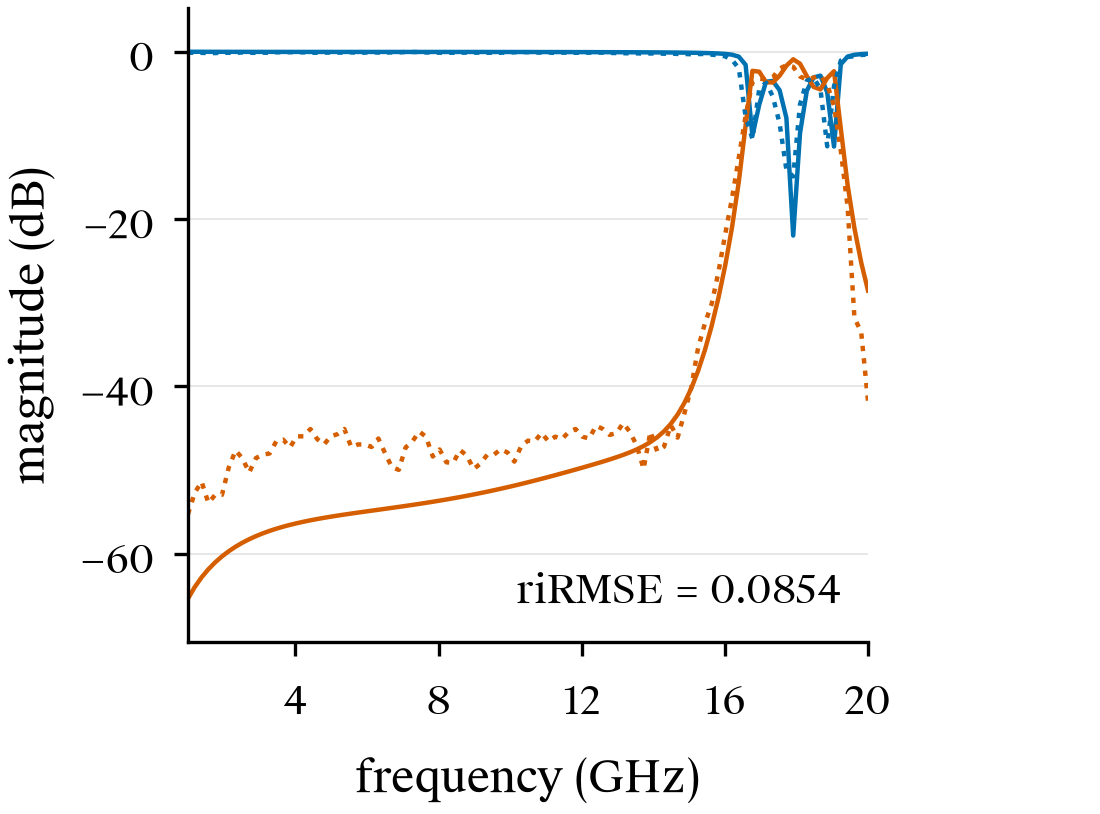}
\caption{}
\end{subfigure}\hspace{0.02\linewidth}
\begin{subfigure}[b]{0.47\linewidth}
\includegraphics[width=\linewidth]{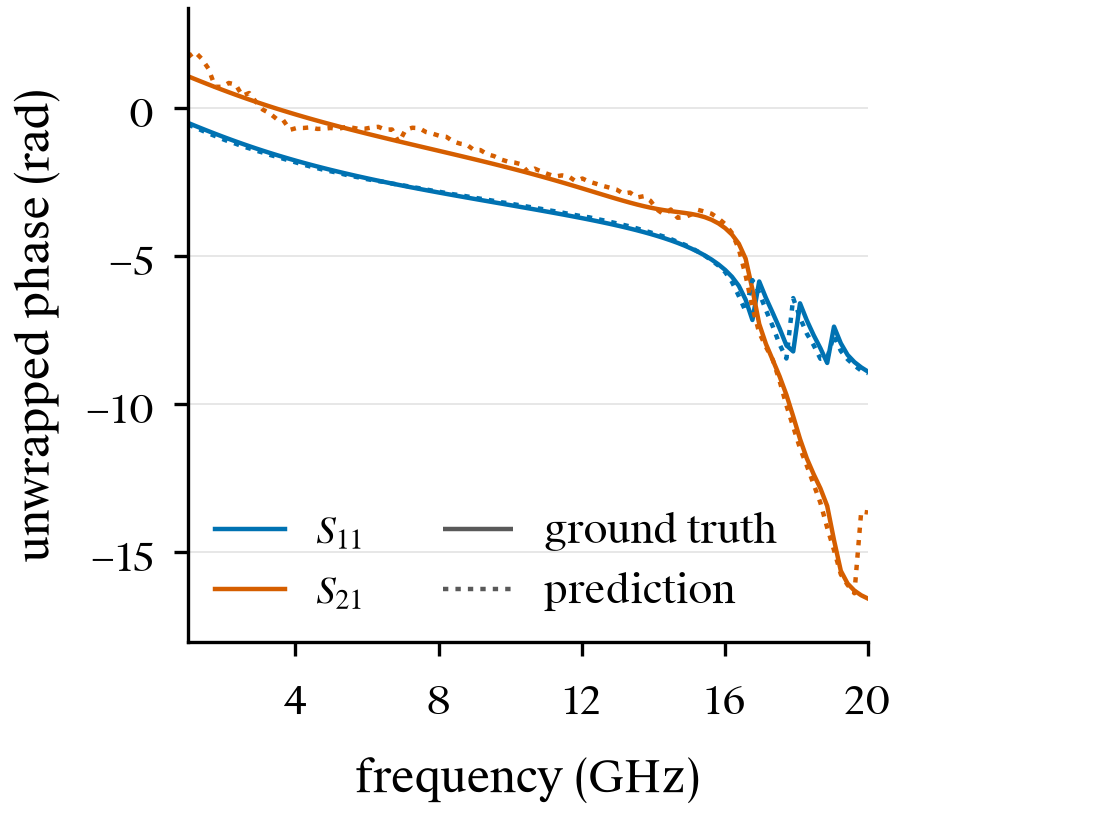}
\caption{}
\end{subfigure}
\caption{\textbf{Example model prediction on a held-out hairpin filter.} All panels show the same board and excited port. (a, b) Simulated and predicted time-averaged Poynting vector $\mathbf{S}=\tfrac{1}{2}\,\mathrm{Re}(\mathbf{E}\times\mathbf{H}^{*})$ at 18.1\,GHz, near the center of the filter's passband, drawn as streamlines for the reference simulation and for our model at the same 10k probe coordinates. (c, d) Predicted against simulated field magnitude at that frequency, one point per probe, for $|\mathbf{E}|$ and $|\mathbf{H}|$. Both calibrations follow the dashed line at $y=x$ closely over a dynamic range of 80\,dB, which, when measured from the peak, captures 91\% of $|\mathbf{E}|$ values and 97\% of $|\mathbf{H}|$ values in the distribution. (e, f) The predicted S-parameter response against simulation, decomposed into magnitude and phase.}
\label{fig:field-prediction}
\end{figure}

Figure~\ref{fig:field-prediction} shows one field prediction on a held-out hairpin filter, together with the corresponding per-probe field calibration and S-parameters.

\section{Result breakdowns}
\label{app:breakdown}

\paragraph{By held-out family.} Table~\ref{tab:perfamily} reports the out-of-distribution S-parameter results of Table~\ref{tab:bigmodel} for each held-out family. Joint supervision is better on both, and the paired bootstrap intervals of the differences exclude zero in both.

\begin{table}[h]
\centering
\caption{\textbf{Results by held-out family.} The OOD S-parameter results of Table~\ref{tab:bigmodel}, per family; 95\% bootstrap confidence intervals in parentheses. Statistically significant improvements are bold.}
\label{tab:perfamily}
\small
\begin{tabular}{llcc}
\toprule
Family & Model & riRMSE~$\downarrow$ & mag-wMAE (dB)~$\downarrow$\\
\midrule
\multirow{2}{*}{Crossed strips} & Ours, field + S & \textbf{0.046} (0.044, 0.048) & \textbf{0.197} (0.187, 0.207)\\
 & Ours, S only & 0.082 (0.079, 0.085) & 0.389 (0.367, 0.409)\\
\midrule
\multirow{2}{*}{Fishbones} & Ours, field + S & \textbf{0.157} (0.153, 0.162) & \textbf{0.781} (0.749, 0.816)\\
 & Ours, S only & 0.223 (0.218, 0.229) & 1.490 (1.432, 1.554)\\
\bottomrule
\end{tabular}
\end{table}

\paragraph{By true magnitude.} Table~\ref{tab:magnitude} reports the out-of-distribution mean absolute error of $\lvert S\rvert$ in dB for the models of Table~\ref{tab:bigmodel}, binned by the true magnitude. Joint supervision lowers the error in every bin, and error grows as magnitude falls.

\begin{table}[h]
\centering
\caption{\textbf{OOD S-parameter error by true magnitude.} Mean absolute error of $\lvert S\rvert$ in dB on the held-out families.}
\label{tab:magnitude}
\small
\begin{tabular}{lcc}
\toprule
True $\lvert S\rvert$ (dB) & Ours, field + S & Ours, S only\\
\midrule
$>-10$ & 0.45 & 0.90\\
$-10$ to $-20$ & 2.13 & 3.55\\
$-20$ to $-30$ & 4.00 & 6.13\\
$-30$ to $-40$ & 5.54 & 8.04\\
$<-40$ & 7.87 & 12.88\\
\bottomrule
\end{tabular}
\end{table}

\FloatBarrier
\section{Dataset composition}
\label{app:families}

Table~\ref{tab:families} groups the design families by device type, with the number of families and boards in each group: the 25 training families (ID) above and the two held-out families (OOD) below. No board from a held-out family is used in training.

\begin{table}[h]
\centering
\caption{\textbf{Design families by device type.} Number of families, training boards, and test boards per group, for the training families (ID) and the held-out families (OOD).}
\label{tab:families}
\scriptsize
\begin{tabular}{@{}l>{\raggedright\arraybackslash}p{0.37\linewidth}rrr@{}}
\toprule
Device type & Contents & Families & Train boards & Test boards\\
\midrule
\multicolumn{5}{@{}l}{\emph{In distribution: training families}}\\
\quad Transmission lines and interconnects & straight, bent, and meandered lines and line transitions & 5 & 42{,}715 & 1{,}460\\
\quad Filters & low-pass and band-pass filters built from stubs, coupled lines, and resonators & 6 & 59{,}906 & 1{,}358\\
\quad Matching networks & L, T, and $\pi$ stub networks & 3 & 23{,}336 & 865\\
\quad Planar passive elements & gap capacitors, spiral inductors, and split-ring resonators & 3 & 30{,}189 & 793\\
\quad Antennas & monopole and patch antennas & 2 & 20{,}778 & 481\\
\quad Periodic structures & periodic metal arrays & 1 & 10{,}904 & 236\\
\quad BGA packages & single-signal BGA transitions with solder balls & 1 & 9{,}677 & 241\\
\quad Randomized layouts & procedurally randomized rectilinear copper patterns & 4 & 44{,}215 & 708\\
\cmidrule(l){3-5}
\quad Total & & 25 & 241{,}720 & 6{,}142\\
\midrule
\multicolumn{5}{@{}l}{\emph{Out of distribution: held-out families}}\\
\quad Crossed strips & two overlapping perpendicular copper strips forming a plus, T, or L shape & 1 & 0 & 999\\
\quad Fishbones & a copper spine crossed by several full-width copper bars & 1 & 0 & 1{,}001\\
\cmidrule(l){3-5}
\quad Total & & 2 & 0 & 2{,}000\\
\bottomrule
\end{tabular}
\end{table}

\section{Model configuration}
\label{app:config}

Table~\ref{tab:config} gives the configuration of the 340M model. The S-only model uses the same architecture.

\begin{table}[h]
\centering
\caption{\textbf{Configuration of the 340M model.}}
\label{tab:config}
\small
\begin{tabular}{ll}
\toprule
Module & Configuration\\
\midrule
Voxelization & $256^3$ voxels ($\sim$31\,$\mu$m) across the 8\,mm board; $16^3$-voxel patches\\
Patch stem & 3 convolutional layers, kernel 3; (channels, stride) $=(24,1),(48,2),(96,2)$\\
System encoder & 9 blocks, width 1088, 17 heads, FFN ratio 4, QK-norm, 3D RoPE\\
Query encoder & 3 self-attention layers, width 1088, 17 heads, FFN ratio 4\\
Query decoder & 8 cross-attention layers, width 1088, 17 heads, GEGLU feed-forward\\
Field head & linear map to 12 field components and the log-scale $\ell$\\
S-parameter head & MLP with tanh output\\
Parameters & 340{,}341{,}474\\
\bottomrule
\end{tabular}
\end{table}

\section{The field objective: additional tests}
\label{app:loss}

Equation~\eqref{eq:loss} omits the normalizing term of the Student-$t$ log-density, $C(\nu)=\log\Gamma(\tfrac{\nu}{2})-\log\Gamma(\tfrac{\nu+d}{2})+\tfrac{d}{2}\log(\nu\pi)$, so it is a heteroscedastic loss of Student-$t$ form rather than an exact likelihood, and it learns the tail parameter $\nu$. These runs test what including $C(\nu)$ does, and whether the gain over MSE in Table~\ref{tab:ablations} comes from the Student-$t$ tail shape or from the learned per-probe scale.

\paragraph{Design.} We start from the 52M default configuration of Table~\ref{tab:ablations}, in which $\nu$ starts at 5 and is learned without $C(\nu)$ (three seeds), and change one thing at a time: include $C(\nu)$, as \citet{barron2019general} does to learn the shape of a robust loss (one seed); fix $\nu$ at 12, about where the default's learned $\nu$ ends, so that $C(\nu)$ is a constant and the loss is an exact Student-$t$ negative log-likelihood up to the $\beta$-NLL weight (one seed); or replace the Student-$t$ with a heteroscedastic Gaussian negative log-likelihood, its limit as $\nu\to\infty$, with the same learned per-probe scale and $\beta$-NLL weight (three seeds). For reference, the table repeats the impedance-scaled MSE run of Table~\ref{tab:ablations} (three seeds). All runs are scored on the in-distribution (ID) and out-of-distribution (OOD) test sets at the end of training.

\paragraph{Results.} Table~\ref{tab:nu} gives the results. With $C(\nu)$, $\nu$ falls to its floor of 2 during training, and every metric ends far worse than the default. A likely cause is that heavier tails let the model discount the residuals it fits worst. Without $C(\nu)$, the objective is not a likelihood, so the learned $\nu$ (about 12 here and 45 in the 340M joint model) sets the shape of the loss rather than estimating tail weight. With $\nu$ fixed at 12, the results are close to the default, except for higher OOD S-parameter errors. The Gaussian performs comparably in distribution: it is better on field relative error and both S-parameter metrics, roughly equal on $q_{50}$ $\mathbf{E}$, and worse on $q_{50}$ $\mathbf{H}$. Out of distribution, it is better than the default or tied on every metric. Against MSE, the Gaussian has about the same global field and S-parameter errors, but roughly halves $q_{50}$ for both fields in distribution and cuts it by about a third out of distribution. The gain over MSE therefore comes from the learned per-probe scale, not from heavy tails, which makes the simpler Gaussian objective a promising choice for future models; we have not yet tested it at 340M parameters.

\begin{table}[h]
\centering
\caption{\textbf{The Student-$t$ normalizer and tail shape.} Variants of the 52M default configuration of Table~\ref{tab:ablations}, at the end of training. The default and the run with $C(\nu)$ learn $\nu$; for them, the $\nu$ column gives its final value. The default, the Gaussian, and MSE are the mean $\pm$ standard deviation over three seeds; the other runs are one seed each. Best values are bold, second-best values are underlined, and the default is shaded.}
\label{tab:nu}
\scriptsize
\setlength{\tabcolsep}{2pt}
\renewcommand{\arraystretch}{1.05}
\resizebox{\linewidth}{!}{%
\begin{tabular}{lccccc|cc}
\toprule
& & \multicolumn{4}{c|}{\texttt{EMVal-NF}} & \multicolumn{2}{c}{\texttt{EMVal-SP}}\\
\cmidrule(lr){3-6}\cmidrule(lr){7-8}
Variant & $\nu$ & \relL{} $\mathbf{E}$~$\downarrow$ & \relL{} $\mathbf{H}$~$\downarrow$ & $q_{50}$ $\mathbf{E}$~$\downarrow$ & $q_{50}$ $\mathbf{H}$~$\downarrow$ & riRMSE~$\downarrow$ & mag-wMAE (dB)~$\downarrow$\\
\midrule
\multicolumn{8}{l}{\emph{ID}}\\
\rowcolor{gray!12}
default (no $C(\nu)$) & 12.3--12.6 & \pmv{0.274}{0.002} & \pmv{0.252}{0.002} & \underline{\pmv{0.406}{0.009}} & \underline{\pmv{0.509}{0.006}} & \pmv{0.065}{0.003} & \pmv{0.468}{0.008}\\
with $C(\nu)$ & 2.001 & 0.591 & 0.516 & 0.661 & 0.762 & 0.182 & 1.959\\
$\nu$ fixed at 12 & 12 & 0.281 & 0.250 & \textbf{0.394} & \textbf{0.494} & \underline{0.061} & 0.443\\
Gaussian NLL & $\infty$ & \textbf{\pmv{0.257}{0.002}} & \textbf{\pmv{0.231}{0.007}} & \pmv{0.409}{0.012} & \pmv{0.533}{0.005} & \textbf{\pmv{0.058}{0.003}} & \underline{\pmv{0.439}{0.014}}\\
MSE & -- & \underline{\pmv{0.264}{0.013}} & \underline{\pmv{0.234}{0.012}} & \pmv{0.769}{0.015} & \pmv{0.971}{0.036} & \pmv{0.068}{0.022} & \textbf{\pmv{0.420}{0.068}}\\
\midrule
\multicolumn{8}{l}{\emph{OOD}}\\
\rowcolor{gray!12}
default (no $C(\nu)$) & 12.3--12.6 & \pmv{0.401}{0.006} & \pmv{0.411}{0.005} & \pmv{0.529}{0.003} & \pmv{0.655}{0.005} & \pmv{0.133}{0.004} & \pmv{0.817}{0.055}\\
with $C(\nu)$ & 2.001 & 0.717 & 0.744 & 0.796 & 0.896 & 0.291 & 2.643\\
$\nu$ fixed at 12 & 12 & 0.409 & 0.422 & \underline{0.523} & \underline{0.652} & 0.152 & 0.965\\
Gaussian NLL & $\infty$ & \textbf{\pmv{0.368}{0.001}} & \underline{\pmv{0.379}{0.006}} & \textbf{\pmv{0.518}{0.004}} & \textbf{\pmv{0.651}{0.005}} & \textbf{\pmv{0.120}{0.008}} & \textbf{\pmv{0.749}{0.001}}\\
MSE & -- & \underline{\pmv{0.371}{0.015}} & \textbf{\pmv{0.374}{0.015}} & \pmv{0.781}{0.015} & \pmv{0.940}{0.010} & \underline{\pmv{0.128}{0.014}} & \underline{\pmv{0.762}{0.071}}\\
\bottomrule
\end{tabular}}
\end{table}

\section{Neural-operator baseline details}
\label{app:operator-details}

All three models in the architecture comparison use the same training and evaluation data, sampled field-query workload, augmentation, physics-scaled MSE objective, optimizer family, and 80{,}000-step schedule; each is evaluated at its final checkpoint. The learning rate of each baseline is chosen from $\{2.5, 5, 10\}\times10^{-4}$ by in-distribution validation error at step 9{,}000: $2.5\times10^{-4}$ for Transolver and $10^{-3}$ for GINO. Our model uses $2.5\times10^{-4}$ without tuning.

\paragraph{GINO.}
Our GINO implementation uses mesh vertices as its input point cloud. Each vertex is represented by its material properties, interface status, port and excited-port indicators, pin type, and distances to the nearest metal face and excited-port centroid. A radius graph operator maps these features to a $40\times40\times16$ latent grid fitted to the board, its translation margin, and the vertical extent of the field probes. The grid is processed by four width-94 3D FNO blocks with 11 Fourier modes per dimension, after which a second radius graph operator evaluates the latent representation at the exact field-query coordinates. Query material and distance features are concatenated before the output head, which predicts the 12 real-valued components of the complex $\mathbf{E}$ and $\mathbf{H}$ vectors. Frequency and excited-port embeddings condition the input graph operator, FNO blocks, and query readout. We use input and output graph radii of 2.0 and 1.5\,mm, respectively, with at most 64 neighbors. Relative offsets in each graph operator are encoded with a fixed log-spaced Fourier basis and used to predict normalized neighbor weights and channel-wise directional gates. This learned graph kernel and the use of feature-wise linear modulation for conditioning are adaptations of the reference GINO architecture~\citep{li2023gino}.

\paragraph{Transolver.}
Our Transolver implementation follows the Physics-Attention sequence of learned slicing, self-attention between slice tokens, and deslicing to the input points~\citep{wu2024transolver}. Because the resulting representation is defined on the input point set, we group field queries by frequency and concatenate the queries for each group with a copy of the geometry mesh. Mesh vertices carry coordinate, material, interface, port, excited-port, and pin-type features. Query points carry their coordinates and local material properties and are assigned the default non-interface, non-port, and no-pin values; no separate query-type embedding is used. Frequency conditions each Physics-Attention layer through feature-wise linear modulation. We use 11 layers of width 640, 10 attention heads, and 64 slice tokens, with the Linear-GELU-Linear preprocessing of the point features from the original Transolver. The final field head is applied only to the desliced query-point representations, and predictions at the mesh vertices are discarded. Because the query points take part in slice aggregation, each prediction depends on how many queries share the forward pass, so all three models are trained and evaluated with the same 2{,}048 field queries per frequency.

\section{Transfer learning: resonance detection}
\label{app:transfer}

\begin{table}[h]
\centering
\caption{\textbf{Transfer to resonance detection.} Held-out boards (2{,}812 board-port entries, 1{,}158 resonant): resonance AUROC and frequency MAE (GHz) against the number of fine-tuning boards $N$. Fine-tuned: mean $\pm$ standard deviation over three seeds. From scratch: one seed at each size. AUROC of 0.5 is chance; predicting a constant 10.5\,GHz, the band center, gives a frequency MAE of 3.45\,GHz.}
\label{tab:transfer}
\small
\setlength{\tabcolsep}{4.5pt}
\begin{tabular}{rcccccccc}
\toprule
 & \multicolumn{2}{c}{Fine-tuned, field + S} & \multicolumn{2}{c}{Fine-tuned, S only} & \multicolumn{2}{c}{From scratch, 340M} & \multicolumn{2}{c}{From scratch, 52M}\\
\cmidrule(lr){2-3}\cmidrule(lr){4-5}\cmidrule(lr){6-7}\cmidrule(lr){8-9}
$N$ & AUROC~$\uparrow$ & MAE~$\downarrow$ & AUROC~$\uparrow$ & MAE~$\downarrow$ & AUROC~$\uparrow$ & MAE~$\downarrow$ & AUROC~$\uparrow$ & MAE~$\downarrow$\\
\midrule
128 & \textbf{\pmv{0.79}{0.03}} & \textbf{\pmv{3.49}{0.22}} & \pmv{0.71}{0.01} & \pmv{3.53}{0.12} & 0.71 & 3.98 & 0.68 & 4.38\\
512 & \textbf{\pmv{0.81}{0.01}} & \textbf{\pmv{3.25}{0.04}} & \pmv{0.69}{0.03} & \pmv{3.48}{0.08} & 0.74 & 3.55 & 0.70 & 3.48\\
2{,}048 & \textbf{\pmv{0.81}{0.01}} & \textbf{\pmv{3.30}{0.05}} & \pmv{0.73}{0.01} & \pmv{3.35}{0.05} & 0.75 & 3.44 & 0.74 & 3.70\\
8{,}192 & \textbf{\pmv{0.83}{0.01}} & \textbf{\pmv{2.98}{0.11}} & \pmv{0.79}{0.00} & \pmv{3.15}{0.04} & 0.76 & 3.65 & 0.75 & 3.60\\
\bottomrule
\end{tabular}
\end{table}

\begin{table}[h]
\centering
\caption{\textbf{Resonance F1 at a presence probability of 0.5.} Same runs and held-out entries as Table~\ref{tab:transfer}. The from-scratch models call only 1\% to 33\% of held-out entries resonant, against 41\% truly resonant, so their F1 falls below 0.58, the F1 of always predicting resonant; AUROC (Table~\ref{tab:transfer}) does not depend on the threshold.}
\label{tab:transfer-f1}
\small
\begin{tabular}{rcccc}
\toprule
 & \multicolumn{2}{c}{Fine-tuned} & \multicolumn{2}{c}{From scratch}\\
\cmidrule(lr){2-3}\cmidrule(lr){4-5}
$N$ & field + S & S only & 340M & 52M\\
\midrule
128 & \pmv{0.64}{0.08} & \pmv{0.58}{0.05} & 0.03 & 0.13\\
512 & \pmv{0.64}{0.02} & \pmv{0.53}{0.04} & 0.41 & 0.48\\
2{,}048 & \pmv{0.63}{0.05} & \pmv{0.56}{0.01} & 0.41 & 0.50\\
8{,}192 & \pmv{0.69}{0.03} & \pmv{0.67}{0.03} & 0.50 & 0.41\\
\bottomrule
\end{tabular}
\end{table}

\section{Metrics in prior work}
\label{app:metrics}

While there is no widely accepted standard for measuring the accuracy of learned EM models, the metrics \texttt{EMVal} defines follow some of those used in prior work. Our relative $L_2$ field error follows field surrogates, which report normalized $L_1$ or $L_2$ errors~\citep{li2021fourier,gu2022neurolight,chen2022waveynet,lim2022maxwellnet,augenstein2023neural,ma2025pic2osim}. Relative $L_2$ sums squared errors over all probes, so strong fields dominate it. Local $q_{50}$, the median over probes of each probe's relative error, follows \citet{james2026hypernetworks}, who also take the median because per-point relative error diverges where the true field vanishes. riRMSE follows the real-imaginary RMSE of \citet{sjodin2025circuit}; other S-parameter surrogates report absolute, relative, or $R^2$ errors~\citep{karahan2024inverse,liu2024gnnsp,sahu2025rnn,kim2024traceformer}. mag-wMAE instead measures error in dB, the unit in which RF specifications are written, as \citet{chen2021insertion} do for insertion loss. Feature Selective Validation~\citep{ieee1597_1_2008,duffy2006fsv1,orlandi2006fsv2}, the classical standard for validating EM simulations, compares two curves with scores designed to agree with engineers' visual judgment. It is not used to score learned surrogates.

\end{document}